\documentclass[sigconf]{acmart}

\copyrightyear{2027}
\acmYear{2027}
\setcopyright{cc}
\setcctype{by}
\acmConference[KDD '27]{Proceedings of the 33rd ACM SIGKDD Conference on Knowledge Discovery and Data Mining V.1}{August 01--05, 2027}{San Jose, CA, USA}
\acmBooktitle{Proceedings of the 33rd ACM SIGKDD Conference on Knowledge Discovery and Data Mining V.1 (KDD '27), August 01--05, 2027, San Jose, CA, USA}
\acmDOI{10.1145/3862868.3871252}
\acmISBN{979-8-4007-3134-1/2027/08}
\usepackage{mathtools, bm}
\usepackage{algorithm, algorithmic}

\usepackage{multirow}

\usepackage{enumitem}
\setlist[enumerate]{leftmargin=*}
\setlist[itemize]{leftmargin=*}

\usepackage[capitalise]{cleveref}

\newcommand{\Call}[2]{\textsc{#1}\if\relax\detokenize{#2}\relax\else(#2)\fi}
\newcommand{\bb}[1]{\mathbb{#1}}
\newcommand{\bbr}[0]{\bb{R}}
\newcommand{\bbrn}[0]{\bb{R}^n}

\newcommand{\st}[0]{\text{ s.t. }}
\newcommand{\tr}[0]{^\intercal}

\makeatletter
\@ifundefined{vvmathbb}%
  {\newcommand{\indicator}[1]{\mathbf{1}\left[#1 \right]}}%
  {\newcommand{\indicator}[1]{\vvmathbb{1}\left[#1 \right]}}
\makeatother

\DeclareMathOperator*{\argmin}{argmin}

\DeclareMathOperator{\diag}{diag}

\begin{document}

\title{Computing an Accuracy-Complexity Tradeoff Frontier of Sum-of-Rules Models}

\author{George Lyu}
\affiliation{%
  \institution{Massachusetts Institute of Technology}
  \city{Cambridge}
  \state{MA}
  \country{United States}
}
\email{glyu@mit.edu}
\author{Youngjae Shim}
\affiliation{%
  \institution{Massachusetts Institute of Technology}
  \city{Cambridge}
  \state{MA}
  \country{United States}
}
\email{yjshim@mit.edu}
\author{Paulo Cortez}
\affiliation{%
  \institution{University of Minho}
  \department{ALGORITMI Center, Dep. of Information Systems}
  \city{Guimar\~{a}es}
  \country{Portugal}
}
\email{pcortez@dsi.uminho.pt}
\author{Rahul Mazumder}
\affiliation{%
  \institution{Massachusetts Institute of Technology}
  \city{Cambridge}
  \state{MA}
  \country{United States}
}
\email{rahulmaz@mit.edu}

\begin{abstract}
Sum-of-rules (SoR) models balance accuracy with interpretability: a user can easily read through the yes/no conditions that make up each rule, which is useful in critical domains
where predictions must be auditable. Thus, in addition to accuracy, a SoR model must optimize for complexity objectives like the number of included rules or splits. This is a challenging optimization problem: exponentially many rules can be built on a dataset, and there may be exponentially many solutions in the resulting accuracy-complexity tradeoff frontier. We propose SURPASS, a novel combination of mathematical optimization and evolutionary computation that simultaneously optimizes accuracy and any number of given complexity objectives. A single execution returns a frontier of many SoR models. By contrast, existing methods return only a single model and often optimize for only one complexity objective.
Furthermore, we build rules from scratch via local search, avoiding the ensemble distillation used by many existing methods. On 38 of 43 datasets, we attain larger test hypervolume than every baseline. On instances exceeding 100k rows, our 2-objective method trains faster than every baseline.
\end{abstract}



\maketitle

\section{Introduction}\label{sec:intro}

Decision-makers demand predictive machine learning
models that are interpretable. If users understand how a model makes predictions, they can validate it against domain expertise, trust it more, and extract actionable insights into how the inputs interact to drive the outputs. Interpretability is particularly relevant when decisions must be audited for ethical and safety concerns (e.g., healthcare, public policy, manufacturing, energy).

\begin{figure}
    \centering
    \includegraphics[width=\linewidth]{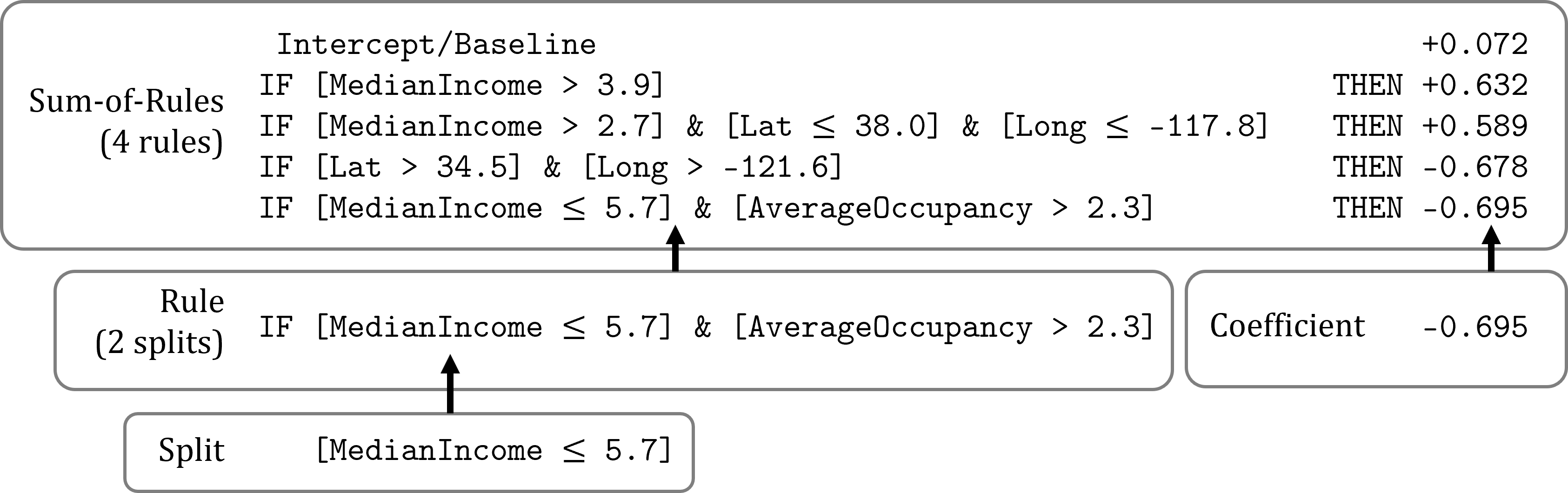}
    \caption{Example sum-of-rules model for predicting housing values \cite{OpenML2025}. One particular rule is highlighted.}
    \label{fig:sor_scorecard}
\end{figure}

We focus on \emph{rule-based} interpretable models \cite{Liu2026, Wei2019}. The fundamental building block of a rule is a \emph{split}. A split is a yes/no question that tests if an observation's feature value satisfies a certain condition, such as {\ttfamily [MedianIncome $\leq 5.7$]}. A \emph{rule} is a set of one or more splits. An observation satisfies/activates a rule if it satisfies all of the rule's splits. Each rule is associated with a numeric \emph{coefficient}; if an observation satisfies a rule, then the observation's prediction is changed by the value of the coefficient.

A logical extension is a collection of rules. \emph{Decision trees} \cite{Breiman1984} are the most ubiquitous rule-based model, consisting of a flowchart in which an observation follows a sequence of splits from the root node to a leaf that makes the prediction. Each root-to-leaf path is a rule formed from the encountered splits.

Shallow decision trees are reasonably interpretable. At the opposite end is a \emph{decision tree ensemble}, which makes predictions by aggregating the outputs of hundreds of trees \cite{Chen2016, Ke2017}. Ensembles have state-of-the-art predictive performance for tabular data. Although tree ensembles are rule-based, they often contain thousands of rules, which makes them unreasonable to parse. Consequently, they are considered uninterpretable black-box models in most cases. This epitomizes the \textbf{tradeoff between accuracy and interpretability}.

Our work focuses on \textbf{Sum-of-Rules (SoR)} models. A SoR model consists of a collection of rules. A prediction is made by identifying the rules that an observation satisfies, then summing the coefficients of those rules (\cref{fig:sor_scorecard}). A key distinction between SoR models and decision trees is that in a SoR, it is possible (and likely) that an observation satisfies multiple rules. This property gives SoR models greater flexibility: an observation always satisfies exactly one leaf in a tree, so a tree with $K$ leaves has at most $K$ possible prediction values; in a SoR with $K$ rules, observations can activate up to $2^K$ combinations of rules, yielding up to $2^K$ possible prediction values.

We quantify the interpretability of a SoR model using complexity metrics, such as the total number of rules (or splits), the number of features used by the rules, or the expected number of rules (or splits) that are activated by an observation. Thus, we propose a novel \textbf{multiobjective} framework for training SoR models that simultaneously optimizes regression or binary classification accuracy and any number of user-defined complexity objectives. SoR models with less complexity (e.g., fewer rules) may be more interpretable, but they may capture fewer predictive interactions between features.

We ultimately wish to obtain a collection of SoR models where each model is optimal for some particular tradeoff between accuracy and complexity. A single execution of our method returns a collection of many SoR models, where each model has the highest accuracy from among models in the collection with the same or less complexity. We refer to such a collection of SoR models as an {\emph{accuracy-complexity tradeoff frontier}} (also known as an approximate Pareto frontier or Pareto set). The frontier we obtain does not have optimality guarantees, but experiments show the frontier has strong empirical accuracy. Obtaining a frontier connects to the idea of Rashomon sets \cite{Rudin2024, Xin2022}: having many models lets the user choose one that best fits domain requirements.

Training a SoR model is a hard discrete problem. Optimally training even a single rule is NP-hard \cite{Feldman2006}, as exponentially many rules can be built on a dataset. Choosing which rules to include in a SoR model is a combinatorial subset-selection problem. Considering multiple complexity objectives compounds the difficulty because many SoR models must be trained to obtain a frontier. We propose a novel framework for addressing these optimization problems at scale, advancing current practice (as discussed below).

\subsection{Related Works}\label{sec:related_works}

Many existing methods train SoR models by distilling rules from pre-trained decision tree ensembles (e.g., random forests \cite{Breiman2001}). Tree Extract \cite{Liu2026} extracts a rule from each path from the root to any leaf or internal node, selecting a subset of rules using integer programming. Tree Extract additionally prunes the lengths of the extracted rules. Alternatively, FIRE \cite{Liu2023} extracts only root-to-leaf rules, using a continuous nonconvex penalty to select and fuse rules into trees to reduce the total number of splits. Another popular approach is RuleFit \cite{Friedman2008}, which selects root-to-leaf rules using Lasso regression.

Alternatively, rules can be built from scratch, which is typically a harder computational problem because a set of rules must first be learned before deciding which rules should be included in the SoR model. GLRM \cite{Wei2019} employs a column generation technique that iteratively proposes new rules. Fast Interpretable Greedy-Tree Sums (FIGS) \cite{Tan2025} builds a very small (and therefore interpretable) collection of decision trees, where an input's prediction is given by the sum of all the trees' outputs. A SoR model can also be constructed via boosting, which evaluates a SoR model's prediction errors to train a new rule to add into the SoR model \cite{imodels2021}. A common framework is AdaBoost \cite{Freund1997}, which often boosts with 1-split rules. Alternatively, FCOGB \cite{Yang2024} selects each new rule with an objective orthogonalized against the rules already in the model.

Each of these methods returns only a single SoR model per algorithm execution. Therefore, obtaining a frontier of models requires a separate execution for each model in the frontier. Except for GLRM, each method optimizes for only a single complexity objective (typically rule count). Tree Extract requires integer programming, which is computationally costly and relies on commercial solvers that may hinder wider adoption. GLRM also uses integer programming, for which they propose a heuristic \cite{aix360, Wei2019}.

\subsection{Main Contributions}

We present \textbf{SURPASS}: \textbf{Su}m-of-\textbf{R}ules \textbf{Pa}reto \textbf{S}et \textbf{S}earch\footnote{SURPASS implementation: {github.com/mazumder-lab/surpass-kdd2027}}. SURPASS is a novel method for training a multiobjective frontier of SoR models by uniting tools from mathematical optimization and evolutionary computing. Starting from random rules, we produce new rules using local search. Then, we extract SoR models using discrete first-order optimization. To maintain a collection of models that fill different regions of the frontier, we use metaheuristics inspired by NSGA-II, one of the most popular multiobjective evolutionary frameworks \cite{Deb2002}. To our knowledge, this is the first approach that combines mathematical optimization with evolutionary methods in a single framework for SoR models. In summary:
\begin{enumerate}
    \item We simultaneously optimize regression or classification accuracy and any number of complexity objectives.
    \item A single execution of our algorithm obtains a multiobjective frontier of many SoR models.
    \item We construct the SoR models at scale from scratch (as opposed to distillation from a pre-trained ensemble).
\end{enumerate}

\section{Learning Formulation}\label{sec:formulation}
Consider regression targets $y \in \bbrn$ and predictors $X \in \bbr^{n \times p}$. A \emph{split} $s$ is a yes/no condition with two properties: $s_\text{feat} \in \{1, \ldots, p\}$ indexes a feature, and $s_\text{set}$ is a set of valid values. For continuous features, $s_\text{set}$ is a ray of the form $(-\infty, \tau]$ or $(\tau, +\infty)$ for some threshold $\tau \in \bbr$. An observation $x$ satisfies split $s$ if $x_{s_\text{feat}} \leq \tau$ or $x_{s_\text{feat}} > \tau$, respectively. For categorical features, $s_\text{set}$ is a subset of the categories of that feature. $x$ satisfies $s$ if $x_{s_\text{feat}} \in s_\text{set}$.

A \emph{rule} is a composition of splits. Observation $x$ satisfies/activates rule $R$ if and only if it satisfies each split in $R$. We write $R(x) = 1$ if observation $x$ satisfies $R$; otherwise $R(x) = 0$. We consider the rules $R_1, \ldots, R_m$, which are all the rules composed of $D$ or fewer splits.

A \emph{sum-of-rules} model consists of coefficients $\beta \in \bbr^m$ on the rules and an intercept $b \in \bbr$. Given an observation $x$, a SoR model returns the prediction $b + \sum_{j=1}^m \beta_j R_j(x)$; it is a linear model that uses rule activations as predictors. Rule $R_j$ is \emph{active} in $\beta \in \bbr^m$ if $\beta_j \neq 0$. We represent a SoR model as the tuple $(\beta, b)$. Our objective is to minimize a given loss function with $L_2$ regularization (which empirically reduces overfitting and extreme coefficients):
\begin{align*}
    \mathcal{L}(\beta, b) := \frac{1}{n} \sum_{i=1}^n \ell_i(\hat y_i) + \alpha \lVert \beta \rVert^2_2,
\end{align*}
where $\ell_i : \bbr \to \bbr$ is the per-observation loss function for observation $i$ and $\hat y_i := b + \sum_{j=1}^m \beta_j R_j(x_i)$. We assume each $\ell_i$ is strictly convex and twice-differentiable, which implies $\mathcal{L}$ is convex, and we assume $\mathcal{L}$ has Lipschitz-continuous gradient. We focus on two such loss functions: least-squares error $\ell_i(\hat y_i) := (\hat y_i - y_i)^2$ for regression; and binary cross-entropy loss $\ell_i(\hat y_i) := -y_i \log(\sigma(\hat y_i)) - (1 - y_i) \log (1 - \sigma (\hat y_i))$ for classification, using the sigmoid $\sigma$.

To quantify interpretability, let each $f_k(R), k = 1, \ldots, \kappa$ measure a different complexity objective of rule $R$. Then, the total complexity of $\beta$ under the $k$-th objective is given by $\tilde f_k(\beta) := \sum_{j=1}^m \indicator{\beta_j \neq 0} f_k(R_j)$. Many useful complexity metrics are separable across rules and therefore comply with this form: $f_k(R) = 1$ makes $\tilde f_k(\beta)$ count the number of active rules; $f_k(R) = |R|$ makes $\tilde f_k(\beta)$ count the total number of splits among active rules. One can also define $f_k(R)$ to measure the number of features referenced by the splits of $R$, the proportion of training data that satisfy $R$, the expected number of splits in $R$ activated by a random observation, etc. Furthermore, we constrain $\beta$ to have at most $K$ active rules. We minimize $\mathcal{L}(\beta, b)$, controlling the complexity using $u \in \bbr^\kappa_+$:
\begin{align}\label{eq:objective_constrained}
    \min_{(\beta, b) \in \Omega} \mathcal{L}(\beta, b) ~\st~ \tilde f_k(\beta) \leq u_k, \quad \forall k = 1, \ldots, \kappa,
\end{align}
where $\Omega := \{(\beta, b) \in \bbr^m \times \bbr \mid \lVert \beta \rVert_0 \leq K\}$. Our multiobjective goal is to compute solutions to Problem~\eqref{eq:objective_constrained} for many values of $u$ to obtain a frontier of SoR models. A Lagrangian reinterpretation of Problem~\eqref{eq:objective_constrained} is to solve the following for many values of $\lambda \in \bbr^\kappa_+$:
\begin{align}\label{eq:objective_lagrangian}
    \mathcal{P}_\lambda: \quad \min_{(\beta, b) \in \Omega} \mathcal{L}(\beta, b) + \sum_{k=1}^\kappa \lambda_k \tilde f_k(\beta).
\end{align}
Let $F_\lambda(R_j) := \sum_{k=1}^\kappa \lambda_k f_k(R_j)$, so we can collect the combined penalty $\sum_{k=1}^\kappa \lambda_k \tilde f_k(\beta) = \sum_{j=1}^m \indicator{\beta_j \neq 0} F_\lambda(R_j)$. Our work focuses on \eqref{eq:objective_lagrangian}.

\section{SURPASS Framework}
\subsection{Discrete First-Order Methods}\label{sec:dfo}

For fixed $\lambda$, we compute good solutions for $\mathcal{P}_\lambda$ via an iterative hard-thresholding technique \cite{Bertsimas2016,blumensath2009iterative} inspired by first-order convex minimization. Our approach adapts~\cite{Bertsimas2016} to handle the discrete penalty in the objective. Given a current iterate $(\beta^t, b^t)$, we compute the next iterate $(\beta^{t+1}, b^{t+1})$ with smaller objective value.

Since $\mathcal{L}$ has Lipschitz-continuous gradient, there exists $L > 0$ that gives the upper bound $\mathcal{L}(\beta, b) \leq \mathcal{L}(\beta^t, b^t) + \langle \nabla \mathcal{L}(\beta^t, b^t), (\beta, b) - (\beta^t, b^t) \rangle + \frac{L}{2} \lVert (\beta, b) - (\beta^t, b^t) \rVert^2_2$ for all $(\beta, b) \in \bbr^m \times \bbr$ \cite{Nesterov2018}. Replacing $\mathcal{L}(\beta, b)$ in \eqref{eq:objective_lagrangian} with this upper bound, completing the square, and minimizing with respect to $\beta, b$ yields

\begin{align}
    (\beta^{t+1}, b^{t+1}) \in& \argmin_{(\beta, b) \in \Omega} \bigg\{ \frac{L}{2} \left\lVert (\beta, b) - \left( (\beta^t, b^t) - \frac{1}{L} \nabla \mathcal{L}(\beta^t, b^t) \right) \right\rVert^2_2 \notag \\
    &\qquad\qquad + \sum_{j=1}^m \indicator{\beta_j \neq 0} F_\lambda(R_j) \bigg\}. \label{eq:iht_value}
\end{align}
The objective in~\eqref{eq:iht_value} separates over $\beta, b$. The optimal intercept is the gradient step $b^{t+1} = b^t - \frac{1}{L} \frac{\partial \mathcal{L}(\beta^t, b^t)}{\partial b}$. Each $\beta_j$ contributes $\frac{L}{2} \left( \beta_j - \tilde \beta_j \right)^2 + \indicator{\beta_j \neq 0} F_\lambda(R_j)$, where $\tilde \beta_j := \beta_j^t - \frac{1}{L} \frac{\partial \mathcal{L}(\beta^t, b^t)}{\partial \beta_j}$. Ignoring the $\lVert \beta \rVert_0 \leq K$ constraint in $\Omega$, an optimum is $\beta_j^{t+1} = \tilde \beta_j$ if $\delta_j \leq 0$ and $\beta_j^{t+1} = 0$ otherwise, where $\delta_j := -\frac{L}{2} \tilde \beta_j^2 + F_\lambda(R_j)$ is the change in objective from setting $\beta_j^{t+1}$ to $\tilde \beta_j$ instead of $0$. Finally, considering the  $\lVert \beta \rVert_0 \leq K$ constraint, if there are more than $K$ indices $j$ where $\beta_j^{t+1}\neq0$ (caused by $\delta_j\leq 0$), then an optimum is obtained by setting $\beta_j^{t+1} = 0$ for all $j$ outside the $K$ indices with the most negative $\delta_j$ (guaranteeing $\lVert \beta^{t+1} \rVert_0 \leq K$).

We iterate until no coefficient changes by more than $10^{-4}$ in an iteration, the support of $\beta$ is stable over 21 consecutive iterations, or 1,000 iterations have passed. See \Call{DFODescent}{} in \cref{alg:iht}. Once we have the support of $\beta$, we compute a solution to \eqref{eq:objective_lagrangian} by solving the convex problem
\begin{align*}
    \Call{Backfit}{\beta^{t'}} := \argmin_{\beta, b} \left\{ \mathcal{L}(\beta, b) \mid \text{ $\beta_j = 0$, $\forall j$ where $\beta^{t'}_j = 0$}\right\},
\end{align*}
where $\beta^{t'}$ is the last iterate. $\Call{Backfit}{\beta^{t'}}$ finds minimizing solutions for $\mathcal{L}(\beta, b)$ constraining $\beta$ to the same support as $\beta^{t'}$. This two-stage procedure is overall faster than iterating \eqref{eq:iht_value} to a tight tolerance. Since $\mathcal{L}$ is convex and differentiable, an optimal solution can be found using first- or second-order methods. Under the least-squares loss, \Call{Backfit}{} uses the closed-form solution for ridge regression; under the logistic loss, it uses ridge-penalized iteratively reweighted least squares \cite{Murphy2022}.

\begin{algorithm}
\caption{DFODescent (\cref{sec:dfo})}
\label{alg:iht}
\begin{algorithmic}[1]
\REQUIRE Initial $(\beta^0, b^0) \in \Omega$, objective weights $\lambda \in \bbr^\kappa_+$
\STATE $t \gets 0$
\STATE Compute Lipschitz constant upper-bound $L$ for $\nabla \mathcal{L}$
\STATE While not converged: compute $(\beta^{t+1}, b^{t+1})$ by \cref{eq:iht_value}; $t \gets t+1$
\RETURN $\Call{Backfit}{\beta^t}$
\end{algorithmic}
\end{algorithm}

Derivatives and $L$ for linear and logistic regression are standard \cite{Murphy2022, Nesterov2018}. Define $M\in \bbr^{n \times m}$ by $M_{ij} = R_j(x_i)$, so $M$ is the matrix whose columns are the per-observation rule activations. Let $D = [M, \mathbf{1}]$, $\theta := (\beta, b)$, and $\tilde I := \diag(1, \ldots, 1, 0)$, the identity matrix on the coefficients. Under the least-squares loss, $\nabla \mathcal{L}(\beta, b) = \frac{2}{n} D\tr (D\theta - y) + 2\alpha \tilde I \theta$. Under the logistic loss, $\nabla \mathcal{L}(\beta, b) = \frac{1}{n} D\tr (\sigma(D\theta) - y) + 2\alpha \tilde I \theta$. $L$ upper-bounds the largest Hessian eigenvalue, so we take $L = \lambda_{\max}(\frac{2}{n} D\tr D + 2\alpha \tilde I)$ and $L = \lambda_{\max}(\frac{1}{4n} D\tr D + 2\alpha \tilde I)$ for linear and logistic loss, respectively. We estimate the largest eigenvalue with 10 power-method iterations and upscale the estimate by 1.01. In our implementation, we mean-center each column of $M$ to increase the gradient update coefficient $1/L$, potentially leading to faster convergence. Once \Call{DFODescent}{} finds the support for $\beta$, optimal solutions for $\beta, b$ are computed for the original uncentered rule activations in \Call{Backfit}{}.

We note that instead of $\Call{DFODescent}{}$, we could use an integer programming approach to select the optimal support for $\beta$ similar to Tree Extract \cite{Liu2026}. However, integer optimization solvers do not scale well, especially as we will need to call \Call{DFODescent}{} thousands of times in \cref{sec:main_loop}.

\subsection{Rule Reoptimization}\label{sec:reopt}

\subsubsection{Split Finding}

\Call{DFODescent}{} does not necessarily select the optimal subset of rules, and we later restrict \Call{DFODescent}{} to select from specific collections of rules. Thus, we further improve the returned SoR model by modifying the splits in one of its rules to achieve a local improvement in objective value. By creating new rules using this local search, we obtain quality rules without distillation from a pre-trained rule ensemble.

Formally, given the SoR model parameterized by $(\beta, b)$ and a $\lambda \in \bbr^\kappa_+$, we minimize $\mathcal{P}_\lambda$ in \eqref{eq:objective_lagrangian} by reoptimizing a given active rule $R_a$: we randomly delete one of its splits $s$ and add a new split $\tilde s$. Let $R := R_a \setminus \{s\}$ be the base rule obtained by deleting $s$ from $R_a$, and let $R_z := R \cup \{\tilde s\}$ be the resulting reoptimized rule. We set $\beta_a = 0$ and reoptimize the new rule's coefficient and the intercept to values $\tilde \beta$ and $\tilde b$, respectively. At this stage, we fix the other coefficients.

To find an optimal split $\tilde s$ to append to the base rule $R$, we use a method inspired by split-finding procedures commonly used for training decision trees \cite{Breiman1984}. Finding splits for rules presents a critical distinction: the splits in rules do not have left/right child nodes as in decision trees. A given observation only has two routing outcomes in a rule: either it satisfies all splits in the rule and is routed to the \texttt{SatisfiedRule} bucket, or the observation fails to satisfy at least one split and is routed to the \texttt{UnsatisfiedRule} bucket. Our method forces observations that do not satisfy $R$ and the observations that do not satisfy the new split $\tilde s$ to always route to the \texttt{UnsatisfiedRule} bucket. We defer details to the \Call{BestSplit}{} algorithm in \cref{sec:rule_reoptimize_appendix}. At a high level, we compute continuous and categorical splits as follows:

\textbf{Continuous Features:} Borrowing heuristics from XGBoost \cite{Chen2016}, we consider $Q$ quantile bins of the training data and consider the bin boundaries as candidates for the split threshold. We score each candidate using per-bin statistics based on $\ell'_i, \ell''_i$.

\textbf{Categorical Features:} We construct a split's valid set to be a subset of the category labels. This avoids one-hot encoding and permits more expressive splits. Following LightGBM \cite{Ke2017, lgbmdocs, Fisher1958}, we only consider a contiguous subset of the category labels when sorted based on $\ell'_i, \ell''_i$. We cap the valid set cardinality at $B$ for interpretability, which is also a feature of LightGBM.

\subsubsection{Overall Procedure}\label{sec:reopt_overall}

\Call{BestSplit}{} can be applied to reoptimize all the rules in a given model, but this can be computationally costly. Instead, our overall procedure, \Call{RuleReoptimize}{}, only reoptimizes a single randomly selected active rule $R_a$. For each split in $R_a$, we delete that split, then find a split by \Call{BestSplit}{}. If the objective value using the \Call{BestSplit}{} split is not better than when using the original deleted split, then the deleted split is restored. If neither split improves the objective over having no split, then no split is added, resulting in a decrease in rule length. After processing all the splits, if the resulting rule has fewer splits than the maximum depth $D$, we attempt to grow the length of the resulting rule by calling \Call{BestSplit}{} once more. We remove the old rule $R_a$ from the active support; then, if the new rule $R_z$ improves the loss by more than the penalty $F_\lambda(R_z)$, we add $R_z$ to the active support. Finally, we refit coefficients of active rules. See \cref{alg:reopt} in \cref{sec:rule_reoptimize_appendix}.

\subsection{Multiobjective Algorithm Loop}\label{sec:main_loop}

We combine \Call{DFODescent}{} and \Call{RuleReoptimize}{} to find a collection of models that each have low objective value for $\mathcal{P}_\lambda$ in \eqref{eq:objective_lagrangian} for some $\lambda$, which we call a \emph{frontier}. To formalize, we say that a SoR model $(\beta, b)$ \emph{dominates} another SoR model $(\beta', b')$ if $\mathcal{L}(\beta, b) \leq \mathcal{L}(\beta', b')$ and $\tilde f_k(\beta) \leq \tilde f_k(\beta')$ for all $k = 1, \ldots, \kappa$, with at least one inequality strict. A SoR model is \emph{nondominated} with respect to a given collection of models if it is not dominated by any model in the collection. We wish to find a large collection of nondominated feasible solutions that have low value for the objectives in \eqref{eq:objective_lagrangian}.

\subsubsection{Inspiration From Multiobjective Evolutionary Methods}\label{sec:nsga2_summary}

To handle multiobjective considerations, we draw ideas from NSGA-II \cite{Deb2002}, one of the most popular multiobjective evolutionary frameworks. NSGA-II iteratively evolves a multiobjective frontier of solutions by maintaining a collection of $P$ feasible solutions (the ``population''). Considering the current iteration's population of solutions (``parents"), it generates new feasible solutions (``offspring'') by randomly perturbing the properties of the parents. It merges the original parents with the offspring solutions into a single collection and then deletes all but the $P$ most efficient solutions (``truncation''). These operations repeat $T$ iterations (``generations").

The main value we get from NSGA-II lies in the truncation step. A frontier is composed of multiple solutions that each have low objective value for $\mathcal{P}_\lambda$ for some $\lambda$. Thus, we need to track multiple SoR models across each iteration. NSGA-II does this by only keeping the $P$ solutions with the lowest \emph{frontier rank} (breaking ties in frontier rank by keeping solutions with larger \emph{crowding distance}). A fixed population size $P$ ensures computation costs remain stable. Frontier rank and crowding distance have efficient implementations \cite{Deb2002}.

The frontier rank $r_\mathcal{M}(\beta, b)$ of a given model $(\beta, b)$ with respect to the reference population $\mathcal{M}$ is the number of times one must delete the current nondominated frontier of models from the population before the given model becomes nondominated. $r_\mathcal{M}(\beta, b)$ is recursively defined to be $r_\mathcal{M}(\beta, b) := 0$ if $(\beta, b)$ is nondominated, and otherwise $r_\mathcal{M}(\beta, b) := 1 + \max \{r_\mathcal{M}(\beta', b') \mid (\beta', b') \text{ dominates } (\beta, b)\}$.

Crowding distance describes the distance between a model and its nearest neighbors in objective space, so a model with large crowding distance tends to have more diverse composition. Selecting for larger crowding distance encourages the population toward under-represented regions of the frontier. We defer details (formalization, algorithm) to \cite{Deb2002} since crowding distance is standard in NSGA-II and is only a tie-breaker.

\subsubsection{Mathematical Optimization Goes Beyond NSGA-II}

\Call{DFODescent}{} and \Call{RuleReoptimize}{} use mathematical optimization to improve a SoR model's objective value. The value is guaranteed to not increase under a quadratic approximation of \cref{eq:objective_lagrangian} (see \eqref{eq:iht_value}, \eqref{eq:split_taylor}). Our explicit optimization sharply contrasts with standard NSGA-II methods that rely on \emph{random} perturbations to existing solutions. We note that evolutionary frameworks are found to benefit from mathematical optimization (known as \emph{Lamarckian evolution}) in other domains \cite{Elsken2019}. Our approach differs in a complementary way: evolutionary methods enable us to handle multiple objectives, while rules and models are being constructed entirely by mathematical optimization in \Call{DFODescent}{} and \Call{RuleReoptimize}{}.

\subsubsection{Selecting $\lambda$}\label{sec:objective_weights}
To apply our mathematical optimization approaches, we first need to select a weight vector $\lambda \in \bbr^\kappa_+$ for $\mathcal{P}_\lambda$ in \eqref{eq:objective_lagrangian}. Each iteration, we use a different $\lambda$ so we can explore different regions of the frontier. We sample $(w_0, \ldots, w_\kappa) \in (0, 1)^{\kappa+1}$ uniformly from the simplex (i.e., uniform Dirichlet distribution). For each $k = 1,\ldots, \kappa$, we set $\lambda_k = (w_k / w_0) (\rho_0 / \rho_k)$, where $\rho_0$ and $\rho_k$ are the min-max ranges of the $\mathcal{L}$ values and the $\tilde f_k$ values in the current nondominated frontier, respectively. If $\rho_0 = 0$, then $\lambda = 0$; if $\rho_k = 0$, then $\lambda_k = 0$.

Sampling from the simplex considers directions along the entire frontier. Min-max scaling ensures objectives are considered on a similar scale. This $\lambda$ sampling does not require tuning, which is an advantage over techniques that sample from pre-determined grids of values. Sampling uniformly from the simplex is a well-established scalarization idea in both evolutionary computation \cite{Jaszkiewicz2002} and in other optimization domains \cite{Paria2020}.

Additionally, every $T'$ generations (starting on the first generation), we set $\lambda = 0$ to purely prioritize loss minimization. This encourages search toward high-complexity models that are harder to construct because they consider more rules and splits.

\subsubsection{Per-Generation Operations}

Our overall workflow maintains a population of $P$ models $\mathcal{M}$ that are feasible for \eqref{eq:objective_lagrangian}. Each iteration:

\begin{enumerate}
    \item Generate objective weights $\lambda \in \bbr^\kappa_+$ for $\mathcal{P}_\lambda$ as in \cref{sec:objective_weights}.
    \item For each (parent) SoR model in $\mathcal{M}$, use its coefficients as an initial solution in a call to $\Call{DFODescent}{}$ to obtain a new (offspring) SoR model. This yields $P$ total offspring SoR models. For computational tractability, instead of searching over all rules, we only search over rules that are active in at least one SoR model in the current population. In other words, we restrict the search such that $\beta_j = 0$ for all $j \not \in J^\mathcal{M} := \{j \in [m] \mid \exists (\beta, b) \in \mathcal{M}, \beta_j \neq 0\}$, where $J^\mathcal{M}$ indexes the rules active in at least one model in $\mathcal{M}$.
    \item Identify the offspring SoR models with frontier rank less than $E$. Apply $\Call{RuleReoptimize}{}$ to each of these ``elite offspring". $E$ balances computational effort with search breadth.
    \item Merge the reoptimized elite offspring, the non-elite offspring, and the parents. Truncate the population: keep only the $P$ models with lowest frontier rank; break ties with crowding distance.
\end{enumerate}

\begin{figure}
    \centering
    \includegraphics[width=0.8\linewidth]{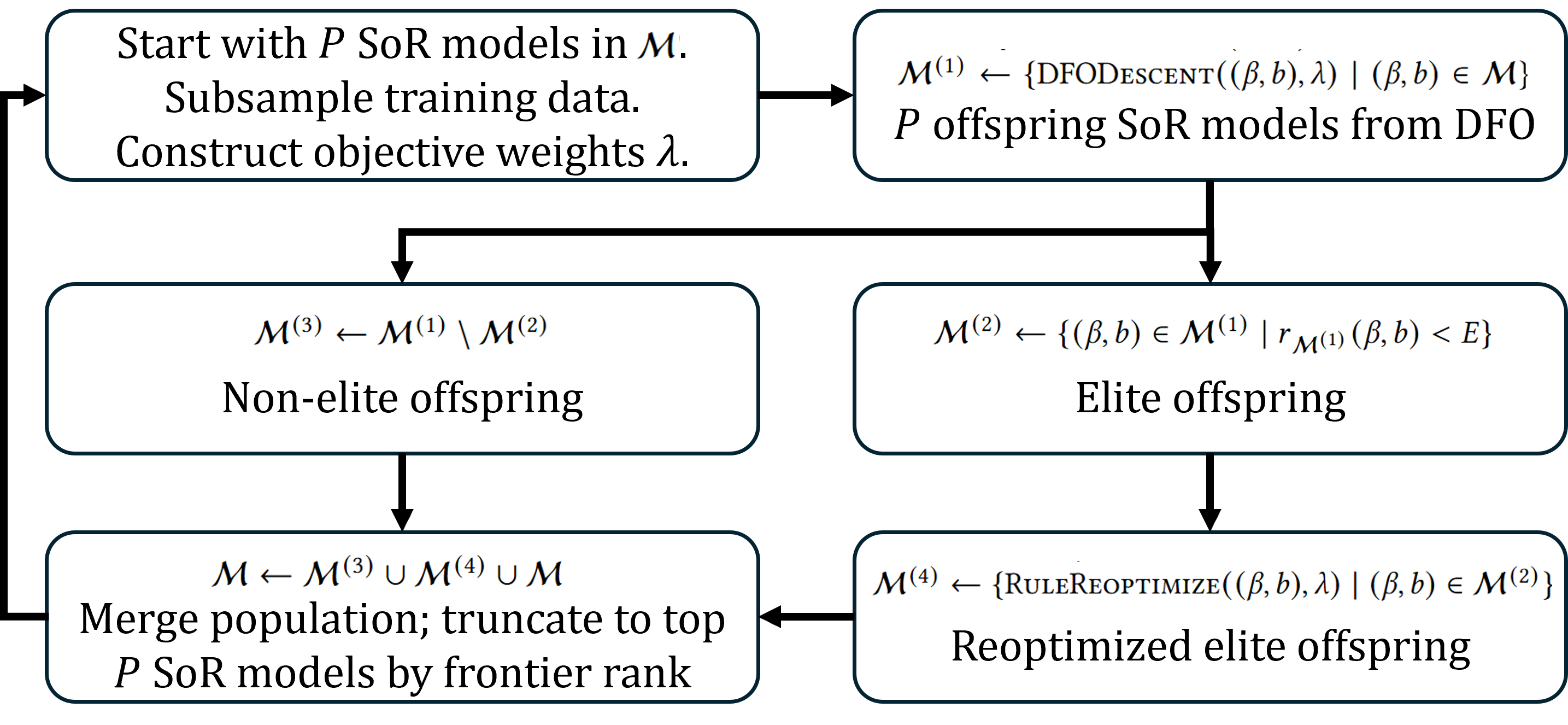}
    \caption{Per-generation SURPASS operations (\cref{alg:surpass}).}
    \label{fig:ga_loop}
\end{figure}

At each stage, we remove redundant splits from rules, deduplicate models with identical active rules, and discard models with no active rules. We additionally use stochastic subsampling to reduce the per-generation computational effort: in each generation, $\eta$ samples are drawn from the dataset uniformly without replacement, and all per-generation operations are restricted to this subsample (including refitting and rescoring the parents before truncation). If $\eta > n$, then the entire training set is used without subsampling. Subsampling is well-established in genetic algorithms \cite{Gathercole1994} and continuous optimization and may prevent premature convergence \cite{Kleinberg2018}. After the last generation, coefficients and intercepts are refit on the entire dataset via $\Call{Backfit}{}$. See \cref{alg:surpass} and \cref{fig:ga_loop}.

The evolutionary framework helps \Call{DFODescent}{} avoid getting stuck in suboptimal local minima: the $P$ parents/initial solutions change each iteration, and the collection of rules $J^\mathcal{M}$ changes due to truncation and \Call{RuleReoptimize}{}.

\subsubsection{Initialization}\label{sec:init}

To initialize $\mathcal{M}$, we construct each of the $P$ models independently, drawing every choice below uniformly at random. A model is given $1$ to $K$ active rules; each rule is given $1$ to $D$ splits. Each split is given a feature index and a valid set. For a continuous feature, the valid set is a ray whose threshold is from an observed training value and whose direction $\leq, >$ is assigned randomly. For a categorical feature, the valid set is a subset of $1$ to $B$ category labels. Coefficients are then fit via $\Call{Backfit}{}$ on the first iteration's subsample of training data. We use random initialization to avoid the cost of pre-training a rule ensemble.

\begin{algorithm}
\caption{SURPASS (\cref{sec:main_loop})}
\label{alg:surpass}
\begin{algorithmic}[1]
\STATE $\mathcal{M} \gets$ initial population of $P$ SoR models (\cref{sec:init})
\FOR{$t = 0, \ldots, T - 1$}
    \STATE Draw $\eta$-size subsample to use for operations this iteration
    \STATE Sample $\lambda$ as in \cref{sec:objective_weights}
    \STATE $\mathcal{M}^{(1)} \gets \{\Call{DFODescent}{(\beta, b), \lambda} \mid (\beta, b) \in \mathcal{M}\}$, restricting search to rules in $J^\mathcal{M}$ (\cref{sec:dfo})
    \STATE $\mathcal{M}^{(2)} \gets \{(\beta, b) \in \mathcal{M}^{(1)} \mid r_{\mathcal{M}^{(1)}}(\beta, b) < E\}$
    \STATE $\mathcal{M}^{(3)} \gets \mathcal{M}^{(1)} \setminus \mathcal{M}^{(2)}$
    \STATE $\mathcal{M}^{(4)} \gets \{\Call{RuleReoptimize}{(\beta, b), \lambda} \mid (\beta, b) \in \mathcal{M}^{(2)}\}$ (\cref{sec:reopt})
    \STATE $\mathcal{M} \gets \mathcal{M}^{(3)} \cup \mathcal{M}^{(4)} \cup \mathcal{M}$
    \STATE Truncate $\mathcal{M}$ to $P$ models by frontier rank (\cref{sec:nsga2_summary})
\ENDFOR
\STATE Refit each model in $\mathcal{M}$ over full training data via $\Call{Backfit}{}$
\RETURN nondominated models in $\mathcal{M}$
\end{algorithmic}
\end{algorithm}

\section{Experiments}

\subsection{Experiment Setup}

We compare the performance and computational effort of our framework with that of existing methods. For regression, the SoR output is the predicted response; for classification (logistic regression), we pass the SoR output through the sigmoid to get a probability (\cref{sec:formulation}). To emphasize interpretability, we compute a frontier restricted to a maximum of $K=16$ rules, each of which has a maximum of $D=5$ splits. We constrain SURPASS categorical valid sets to have cardinality at most $B=32$.

For now, we consider only one complexity objective: the number of rules (considered in conjunction with $\mathcal{L}$ and the $\lVert \beta \rVert_0 \leq K$ constraint). This is defined by $f_1(R) = 1$ for all rules $R$. We will add another objective in \cref{sec:benchmark_multi}.

\subsubsection{Multiobjective Metrics} It is typical to measure the accuracy of a single SoR model using out-of-sample $R^2$ for regression or AUC for binary classification. However, our goal is to compare {\emph{entire frontiers}} of models, where each frontier was trained by a different algorithm. We compare frontiers using \emph{hypervolume} \cite{Zitzler1998} and \emph{average rank} as defined below.

To define these metrics, we first define the \emph{value function}, denoted $z^*_\mathcal{M}(u_1, \ldots, u_\kappa)$, which is the maximum accuracy ($R^2$ or AUC) from among models in the given frontier $\mathcal{M}$ that satisfy the complexity upper bounds $\tilde f_k(\beta) \leq u_k$ for $k=1,\ldots,\kappa$. If the frontier does not contain any models satisfying the bounds, then $z^*_\mathcal{M}(u_1,\ldots,u_\kappa) = 0$ for regression or $0.5$ for classification. We currently only consider the single rule count complexity objective ($\kappa=1$), but the value function generalizes when we add more complexity objectives later.

\begin{figure}[h]
    \centering
    \begin{minipage}[c]{0.5\linewidth}
        \includegraphics[width=\linewidth]{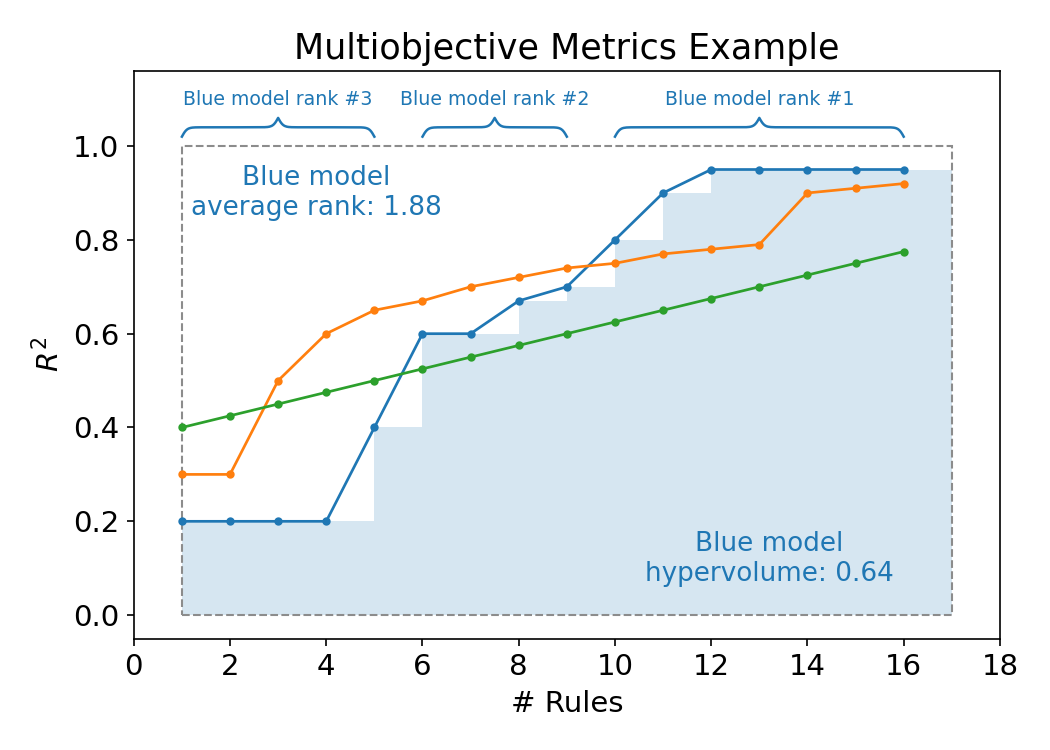}
    \end{minipage}
    \begin{minipage}[c]{0.39\linewidth}
        \caption{The blue model's hypervolume is shaded relative to the reference rectangle (dashed box); rank is annotated.}
        \label{fig:metrics}
    \end{minipage}
\end{figure}

\paragraph{Hypervolume} Hypervolume is commonly used to measure multiobjective performance \cite{Zitzler1998}. In the regression case with the two objectives $R^2$ and rule count, consider the reference rectangle in the 2-dimensional objective space defined by the bounds $[0.0, 1.0]$ on the $R^2$ axis and $[1.0, 17.0]$ on the rule count axis. Given a frontier of models $\mathcal{M}$, the hypervolume is defined as the proportion of the reference rectangle's area that is dominated by any model in $\mathcal{M}$. See \cref{fig:metrics}. (The upper bound $K+1=17$ is used on the rule count axis so that $16$-rule models can contribute to the dominated area.) An alternative interpretation of hypervolume for regression is the average of clipped $R^2$ values $\frac{1}{16} \sum_{u=1}^{16} \max (z_\mathcal{M}^*(u), 0)$. In the classification case, the reference rectangle has bounds $[0.5, 1.0]$ on the AUC axis, and it keeps the $[1.0, 17.0]$ bounds on the rule count axis. Larger hypervolume indicates better performance: a hypervolume of 1 indicates that a 1-rule model achieves perfect accuracy; a hypervolume of 0 indicates that none of the models exceeded 0\% $R^2$ or 50\% AUC.

\paragraph{Average Rank} Given multiple frontiers of models $\mathcal{M}_1, \ldots, \mathcal{M}_q$ and a rule count $u$, the frontier $\mathcal{M}_{\mu}$ has rank \#1 at rule count $u$ if it has the highest value function $z^*_{\mathcal{M}_{\mu}}(u)$ from among the value functions $z^*_{\mathcal{M}_1}(u), \ldots, z^*_{\mathcal{M}_q}(u)$ . It has rank \#2 if it has the second highest value function among the considered frontiers, and so on. In case of ties, all the tied frontiers receive rank equal to the average of the ranks they would have occupied. Ranks are averaged across $u=1,\ldots,16$ to report the final average rank of each method. See \cref{fig:metrics}. A lower average rank indicates better performance.

\subsubsection{Datasets and Resources}
We ran experiments across 10 trials for each of 16 tuning datasets and 44 benchmark datasets from OpenML \cite{OpenML2025}. Datasets are evenly split between regression and classification, and they range from 1k to 1.66M rows before an 80/20 train/test split (\cref{tab:benchmark}; tuning datasets in \cref{sec:tuning}). In the same (trial, dataset) pair, each compared method was given the same train/test split. We standardized regression targets, dropped rows with missing entries, and dropped categorical features with more than 1 thousand unique categories. Our method handles categorical features (\cref{sec:reopt}); for baselines that require numeric-only features, we used one-hot encoding. To prevent data leakage: for each method, we identified the nondominated frontier of instances with respect to \emph{training} $R^2$/AUC. We only considered this frontier of models when evaluating test-data hypervolume/rank. Models were each independently trained on a single AMD EPYC 9474F CPU core with 3.5 GB memory and a 2-hour time limit.

\subsubsection{Tuning}\label{sec:tuning}

\begin{sloppypar}
We tuned the seven hyperparameters in \cref{tab:tuning_path} sequentially in the listed order by varying one at a time while holding the others fixed at a reasonable starting value. We froze the value that best balanced hypervolume, rank, and runtime. The 16 tuning datasets (OpenML ID) were wine\_\allowbreak{}quality (287), puma32H (308), delta\_\allowbreak{}elevators (198), house\_\allowbreak{}sales (42731), CPS1988 (43963), diamonds (42225), medical\_\allowbreak{}charges (42720), and particulate-matter-ukair-2017 (44068) for regression, and kc1 (1067), page-blocks (1021), mammography (310), Amazon\_\allowbreak{}employee\_\allowbreak{}access (4135), adult (1590), higgs (23512), Credit\-Card\-Fraud\-Detection (42397), and Klaverjas\-2018 (41228) for classification.
\end{sloppypar}

Our method appears insensitive to most of the hyperparameters: as long as $T' < \infty$, $T \geq 100$, $P \geq 50$, $Q \geq 128$, and $E \geq 1$, our method performs similarly well. Our method is sensitive to $\alpha$ on classification tasks and to the subsample size $\eta$. Omitting subsampling ($\eta = \infty$) causes out-of-memory errors on larger datasets.

As a rule of thumb, $P$ should be set to about four times the peak nondominated frontier cardinality, which scales exponentially with the number of objectives \cite{Deb2002}. The frontier cardinality should always be below $P$. $T$ should also increase with the frontier cardinality.

\subsection{DFODescent, RuleReoptimize Ablations}\label{sec:ablations}

We evaluate the impact of our \Call{DFODescent}{} and \Call{RuleReoptimize}{} procedures by reviewing the performance when omitting either subroutine. Such an omission causes substantially worse performance: the average hypervolume and rank for the complete method across all benchmark datasets (0.587 and 1.23, respectively) are better than when using only \Call{RuleReoptimize}{} (0.557, 2.03) or only \Call{DFODescent}{} (0.513, 2.74).

\begin{figure}[h]
    \centering
    \includegraphics[width=0.49\linewidth]{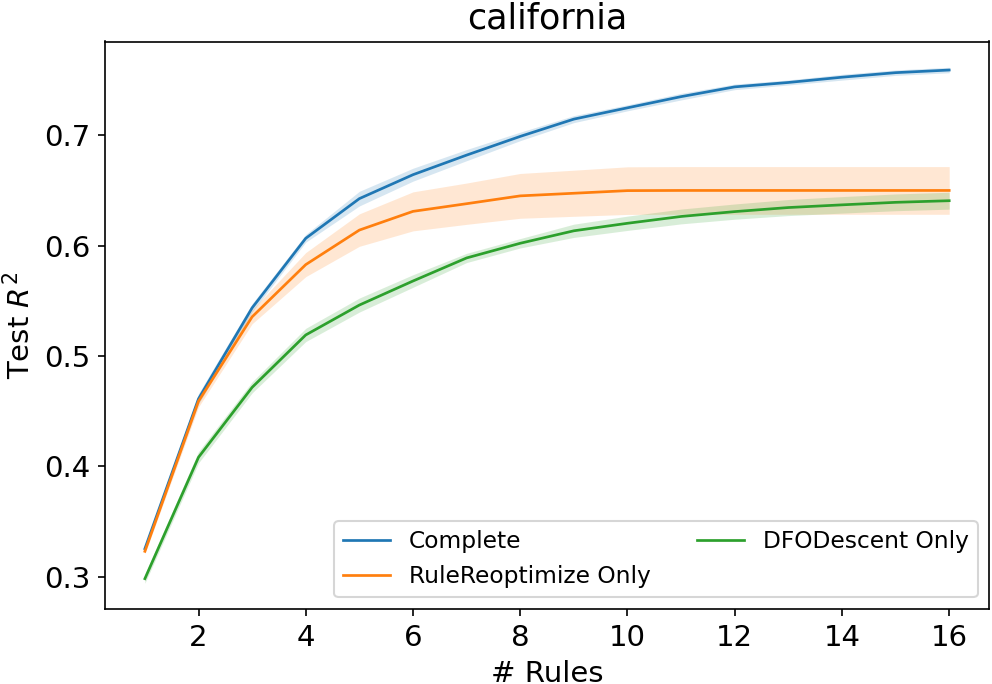}
    \includegraphics[width=0.49\linewidth]{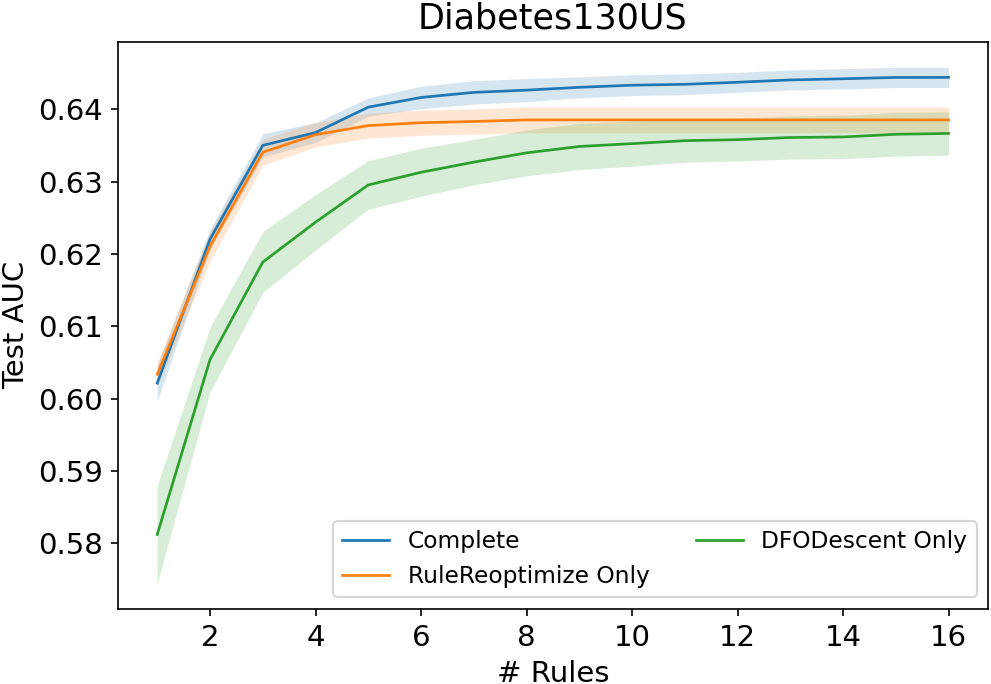}
    \caption{Out-of-sample accuracy and rule count of frontiers trained by the complete SURPASS framework, the framework with only RuleReoptimize, and the framework with only DFODescent. Accuracy ($R^2$, AUC; higher is better) is averaged over 10 trials with 1-standard-error shading. Frontiers for two datasets are shown.}
    \label{fig:front_ablations}
\end{figure}

As in \cref{fig:front_ablations}, using only \Call{RuleReoptimize}{} can match the accuracy of the complete method at low rule counts but drops off substantially at high rule counts. Using only \Call{DFODescent}{} does poorly globally, though the performance may catch up at high rule counts.

This trend indicates that \Call{RuleReoptimize}{} and \Call{DFODescent}{} occupy complementary roles: \Call{RuleReoptimize}{} produces quality rules but cannot move rules across SoR models; \Call{DFODescent}{} finds effective combinations of rules to create whole SoR models and shares good rules between models, but it relies entirely on the quality of the rules already present.

\subsection{Comparison with Exact Frontiers}\label{sec:pareto}

As in the Introduction, training even a single rule is NP-hard. We measure how far SURPASS frontiers are from optimal frontiers. We obtain small instances from the regression benchmark datasets. For each, we binarize the continuous features by splitting each at the training median, and we one-hot encode the categorical features. 19 of the resulting instances have at most 21 (binary) features. For 10 train/test splits, we enumerated every model using up to 3 rules, where each rule used up to 3 splits. We trained a SURPASS frontier ($D=3$; otherwise the same settings and $K=16$ rule cap). For each method, we selected its frontier using the 1-to-3-rule models with lowest training $\mathcal{L}$. The accuracy difference between exact models and SURPASS models is in \cref{tab:exact}. For the 9 instances with at most 11 features, we also fully enumerated all 4-rule models.

\begin{table}[t]
\begin{minipage}[t]{0.44\linewidth}
    \centering
    \caption{Mean (1se) $R^2$ difference between SURPASS and optimal models.}
    \label{tab:exact}
{\tiny
\begin{tabular}{|c c c|}
\hline
\begin{tabular}[c]{@{}c@{}}\# Rules\\in SoR \end{tabular} & \begin{tabular}[c]{@{}c@{}}Train\\$R^2$ diff.\end{tabular} & \begin{tabular}[c]{@{}c@{}}Test\\$R^2$ diff.\end{tabular} \\
\hline
1 & $-$.0002 (.0001) & $+$.0008 (.0008) \\
2 & $-$.0008 (.0002) & $-$.0011 (.0005) \\
3 & $-$.0012 (.0003) & $-$.0001 (.0006) \\
4 & $-$.0020 (.0009) & $-$.0029 (.0019) \\
\hline
\end{tabular}
}
\end{minipage}\hfill
\begin{minipage}[t]{0.52\linewidth}
    \centering
    \caption{SURPASS trained and evaluated with respect to loss and one or more complexities.}
    \label{tab:scaling}
{\tiny
\setlength{\tabcolsep}{3pt}
\begin{tabular}{|l c c c c c c c|}
\hline
Objs & Mins & ND & \begin{tabular}[c]{@{}c@{}}HV:\\R\end{tabular} & \begin{tabular}[c]{@{}c@{}}HV:\\RS\end{tabular} & \begin{tabular}[c]{@{}c@{}}HV:\\RSF\end{tabular} & \begin{tabular}[c]{@{}c@{}}HV:\\RSA\end{tabular} & \begin{tabular}[c]{@{}c@{}}HV:\\RSFA\end{tabular} \\
\hline
R & 2.0 & 4\% & .720 & .669 & .631 & .644 & .608 \\
RS & 2.9 & 28\% & \textbf{.725} & .710 & .698 & .685 & .674 \\
RSF & 3.4 & 29\% & \textbf{.725} & \textbf{.711} & \textbf{.700} & .686 & .675 \\
RSA & 6.6 & 91\% & .720 & .704 & .691 & .695 & .682 \\
RSFA & 7.0 & 90\% & .721 & .705 & .693 & \textbf{.696} & \textbf{.683} \\
\hline
\end{tabular}
}
\end{minipage}
\end{table}

SURPASS's mean train and test $R^2$ are within 0.002 and 0.003 of the optimum at every rule count, respectively. The difference increases as the number of rules grows. Thus, SURPASS can get close to the optimal performance at low complexities, but there may be a larger gap for higher-complexity models.

\subsection{Comparison Over 2 Objectives}\label{sec:benchmark}

We compare our method with eight existing methods: GLRM, Tree Extract, FIRE, FIRE with fusion (FIRE-F), FIGS, RuleFit, Boosted Rules, and FCOGB (see \cref{sec:related_works}). We also add a ninth method, an NSGA-II approach we implemented using DEAP \cite{DEAP}, which builds a SoR collection from scratch without our $\Call{DFODescent}{}$ and $\Call{RuleReoptimize}{}$ procedures. Instead, DEAP randomly swaps rules between SoR models and randomly perturbs the splits within rules, akin to traditional random genetic algorithm operators. Aside from these random operators, DEAP matches the SURPASS population size, generations, and truncation. The purpose of DEAP is to isolate the effect of \Call{DFODescent}{} and \Call{RuleReoptimize}{} in SURPASS by controlling for the population/truncation methods.

All baselines are constrained to $K=16$ max rules with $D=5$ max splits each. Every baseline was tuned on the 16 tuning datasets, one hyperparameter at a time as in \cref{sec:tuning}, see \cref{sec:benchmark_hyperparameters}. Tree Extract and FIRE are designed for regression only, so we apply them to classification by treating the 0/1 class label as a numeric regression target. SURPASS, DEAP, and GLRM can handle additional complexity objectives, so we use the ``(2-obj)" suffix to distinguish the methods in this section that only consider accuracy and rule complexity. Methods in the next section that consider accuracy and both rule and split count have the ``(3-obj)" suffix.

\begin{figure}[h]
    \centering

    \includegraphics[width=0.49\linewidth]{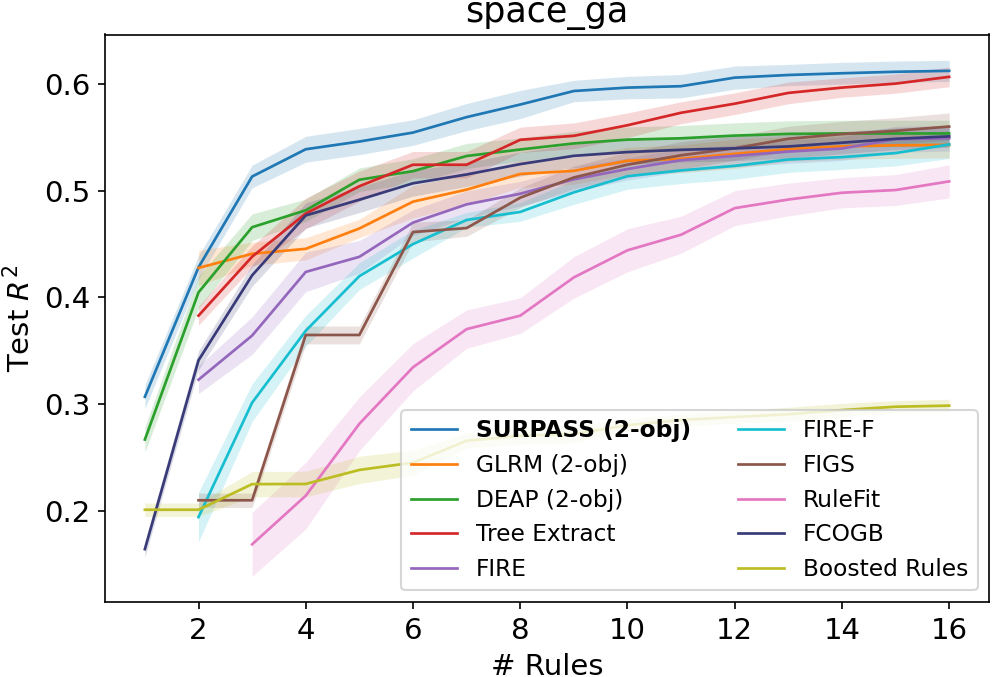}
    \includegraphics[width=0.49\linewidth]{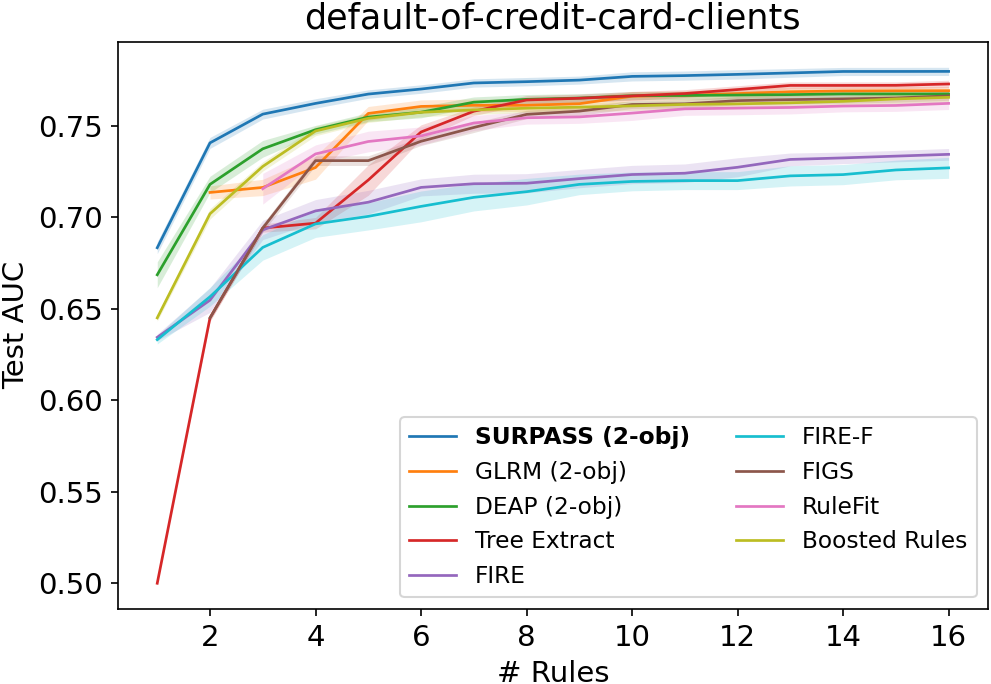}
    \caption{Accuracy and rule count of frontiers trained by SURPASS and other algorithms.}
    \label{fig:front_benchmark2}
\end{figure}

\begin{figure}[h]
    \centering
    \includegraphics[width=0.49\linewidth]{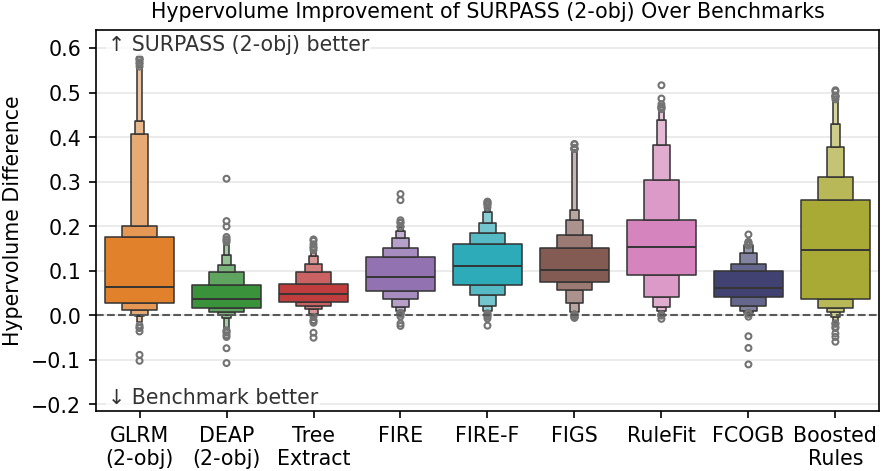}
    \includegraphics[width=0.49\linewidth]{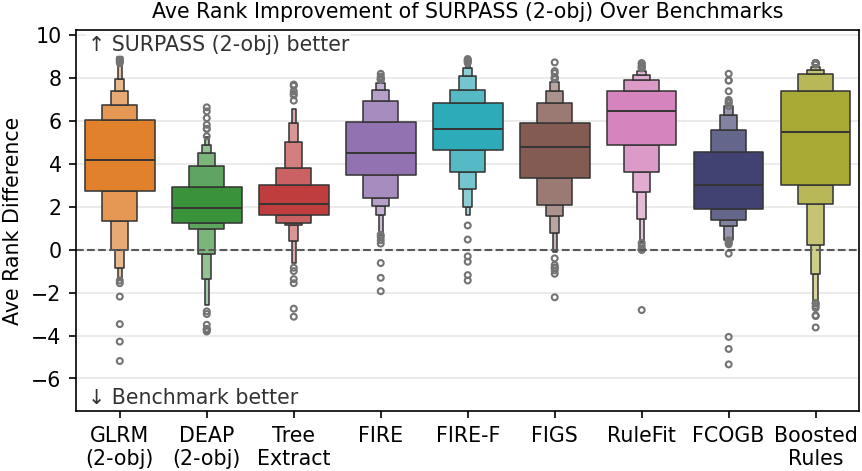}
    \caption{Improvement of SURPASS in test 2-objective hypervolume (left) and average rank (right) over baselines, per trial. Higher indicates SURPASS does better.}
    \label{fig:improve_benchmark2}
\end{figure}

Our method consistently has larger hypervolume and lower rank compared to the baselines. On average, our method has 0.046 and 0.054 higher hypervolume, and 2.07 and 2.41 lower rank, than DEAP and Tree Extract, which are the baselines with consistently highest performance  (\cref{fig:improve_benchmark2}). Aggregating over 10 trials, our method has strictly larger mean test hypervolume than the highest-hypervolume baseline on 38 datasets. Our method tied on 3 datasets (within 0.001 hypervolume) and had lower hypervolume on 2 datasets. On the 44th dataset (airlines), our method was the only one to complete any trial; all baselines ran out of memory, so we omit this dataset from hypervolume comparison. Against each baseline, our models are more accurate at 90-98\% of rule counts (\cref{tab:baselines}). Our method outperforms DEAP, so we conclude \Call{DFODescent}{} and \Call{RuleReoptimize}{} have advantages over random NSGA-II operators. (\cref{fig:front_benchmark2}).

\subsection{Comparison Over 3 Objectives}\label{sec:benchmark_multi}

A major feature of our method is the ability to simultaneously optimize for any number of complexity objectives. We now add a third objective: the total split count from among all rules in a SoR model, given by $f_2(R) = |R|$, which we consider in conjunction with accuracy and the rule count. To accommodate the consequent increase in nondominated frontier cardinality, we increase the SURPASS population $P$ to 400 and the generations $T$ to 150, tuned the same way as in \cref{sec:tuning}, using 3-objective metrics.

GLRM accommodates the split-count objective using an additional penalty. DEAP NSGA-II multiobjectivity supports the split complexity. We similarly grow the population and generations for the 3-objective DEAP. Other baselines do not support split complexity, so we recompute their frontier under three objectives.

To adapt hypervolume for 3 objectives, we use the 3D-reference box with the bounds $[0.0, 1.0]$ on the $R^2$ axis or $[0.5, 1.0]$ on the AUC axis, $[1.0, 17.0]$ on the rule count axis, and $[1.0, 81.0]$ on the split count axis (at most 80 splits can be in a model with $K=16$ rules and $D=5$ splits per rule). We extend the rank metric by recording the ranks achieved by value functions over the $\{1, \ldots, 16\} \times \{1, \ldots, 80\}$ grid of (rule, split) points. The 3-objective hypervolume/average rank metrics naturally favor the methods that directly address all 3 objectives, so the most informative comparison is among the SURPASS, GLRM, and DEAP methods.

\begin{figure}[h]
    \centering
    \includegraphics[width=0.49\linewidth]{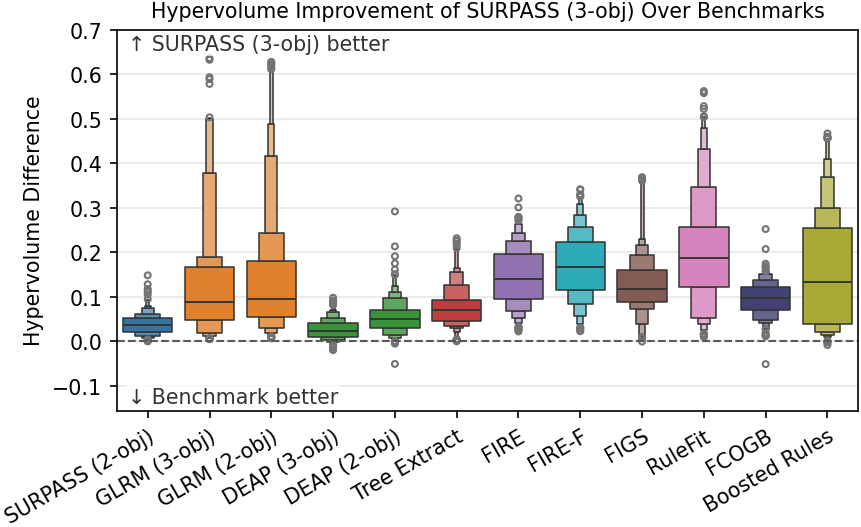}
    \includegraphics[width=0.49\linewidth]{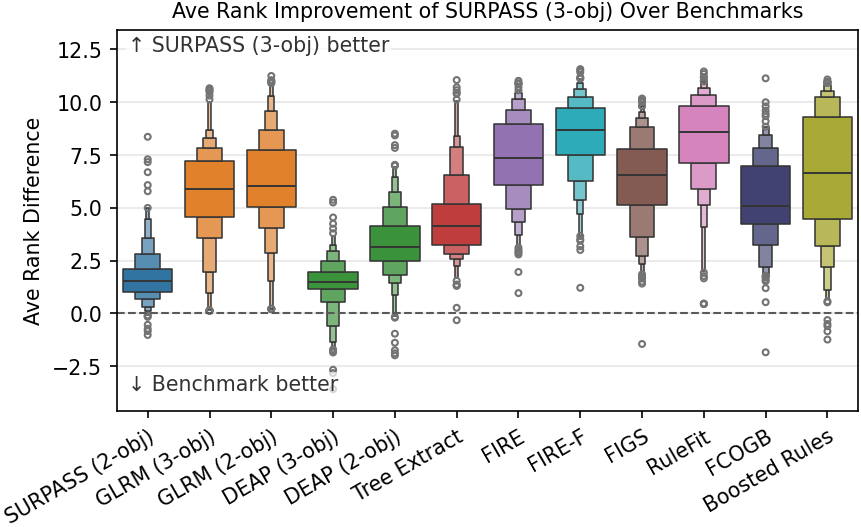}
    \caption{Improvement of 3-objective SURPASS in test 3-objective hypervolume (left) and average rank (right).
    }
    \label{fig:improve_benchmark3}
\end{figure}

Against the non-SURPASS baselines, our method has strictly larger mean test hypervolume than the best baseline on 40 datasets, ties on 1, and trails on 2 datasets (\cref{tab:benchmark}). (Again, only SURPASS completed any trials on the airlines dataset.) On average, we have 0.026 higher hypervolume and 1.46 lower rank than the 3-objective DEAP, the baseline with most consistent performance.

Finally, we compare 2-objective and 3-objective SURPASS frontiers to examine whether explicit consideration of the third objective improves the frontier. In every dataset, the 3-objective frontiers have larger 3-objective hypervolume. A comparable trend holds when comparing 2- and 3-objective GLRM and DEAP models (\cref{fig:improve_benchmark3}).

The hypervolume improvement of 3-objective SURPASS over the 2-objective variant is not an artifact of the larger 3-objective budget. Separate from the above experiment, we trained 3-objective SURPASS on the ``low" 2-objective budget ($P=50, T=100$), and we trained 2-objective SURPASS on the ``high" 3-objective budget ($P=400, T=150$). Across all datasets, the low-budget 3-objective SURPASS has higher 3-objective hypervolume (mean 0.572) than both the high- (0.543) and low-budget (0.541) 2-objective SURPASS. The training seconds of the low-budget 3-objective SURPASS (mean 30) is faster than the high-budget 2-objective SURPASS (140).

\subsection{Computational Effort}

\begin{figure}[h]
    \centering
    \includegraphics[width=0.9\linewidth]{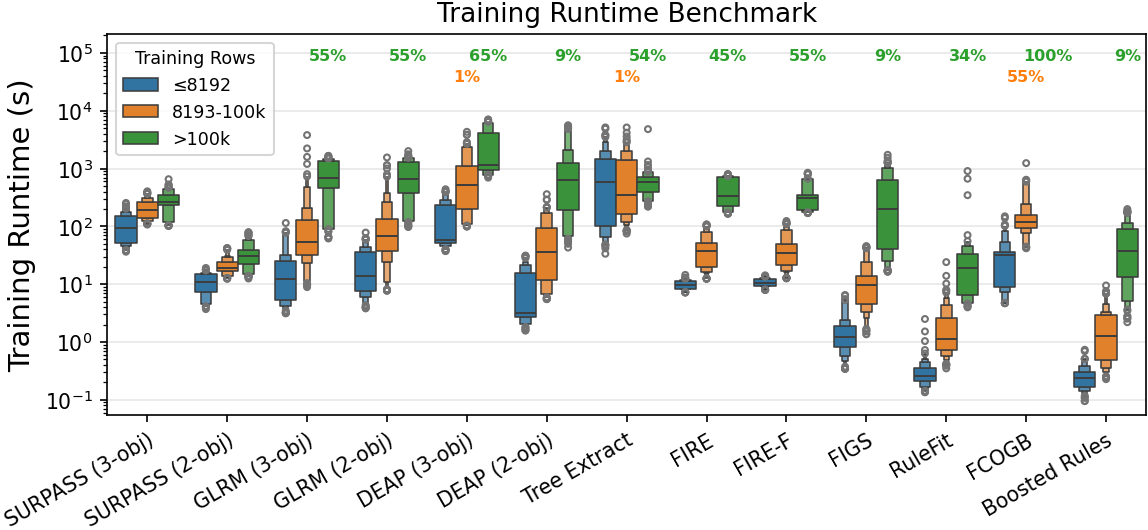}
    \caption{Runtime required to train a frontier of models. Percentage of memory/timeout errors is above each box.}
    \label{fig:runtime}
\end{figure}

We recorded the elapsed time required to fit a frontier of models. For SURPASS and DEAP, which output an entire frontier, this is the time for one execution. For other methods, which obtain frontiers by iteratively training models under a different complexity budget/penalty, we record the time of the entire training sequence. For distillation-based Tree Extract, FIRE, and RuleFit, we include the time required to obtain the initial rule collection (\cref{fig:runtime}).

Our 2-objective SURPASS method was among the fastest methods: the longest runtime across any trial was less than 2 minutes. For the 11 datasets exceeding 100k training rows, our method averaged 34 seconds per frontier, which was faster than the average training time of any other baseline, and at least 18 times faster than the average time of Tree Extract, GLRM, and DEAP (the baselines with the most consistent hypervolume). On smaller datasets, RuleFit, Boosted Rules, and FIGS were often faster, and DEAP and FIRE were comparable, but otherwise SURPASS remained competitive.

SURPASS is likely even faster relative to the baselines than shown here because this comparison only counted runtimes for baseline trials that did not encounter memory (3.5GB) or time (2hr) limit errors. SURPASS completed every trial without error.

Our 3-objective SURPASS method completed its longest trial in 654 seconds. For datasets exceeding 100k rows, our method averaged 283 seconds, which was faster than that of both 3-objective baselines. (It was only slower than RuleFit and Boosted Rules.) For the smaller datasets, our 3-objective method was slower than most baselines by at least an order of magnitude, as it had greater population and generations than the 2-objective SURPASS.

Subsampling caps the number of observations examined each iteration. Avoiding one-hot encoding prevents the number of features from growing too large. We batch and vectorize $\Call{DFODescent}{}$ and $\Call{Backfit}{}$, and we use existing coefficients to warm-start $\Call{Backfit}{}$.

\subsection{Scaling to More Objectives}\label{sec:scaling}

We evaluate how SURPASS scales beyond three objectives. We run 10 train/test seeds over 6 datasets ($\S$ in \cref{tab:benchmark})
at $P = 400$, $T = 150$. In addition to \textbf{rule count (R)} and \textbf{split count (S)}, we consider \textbf{feature count (F)}, where $f_3(R)$ is the number of distinct features in the splits of $R$; and \textbf{expected number of activated rules (A)}, where $f_4(R)$
is the proportion of training data that activates $R$. Mean runtime (minutes), nondominated population proportion (ND), and test hypervolumes (HV) are in \cref{tab:scaling}.

Adding feature complexity, which is correlated with split complexity and can only take finitely many distinct values, barely changes runtime or hypervolume. Adding the continuous-valued expected-rule-activations objective more than doubles runtime, as almost every model becomes nondominated. SURPASS scales best with correlated objectives that take few distinct values.

\subsection{Interpreting Rules}

\begin{figure}[h]
    \centering
    \begin{minipage}[c]{0.6\linewidth}
        \includegraphics[width=\linewidth]{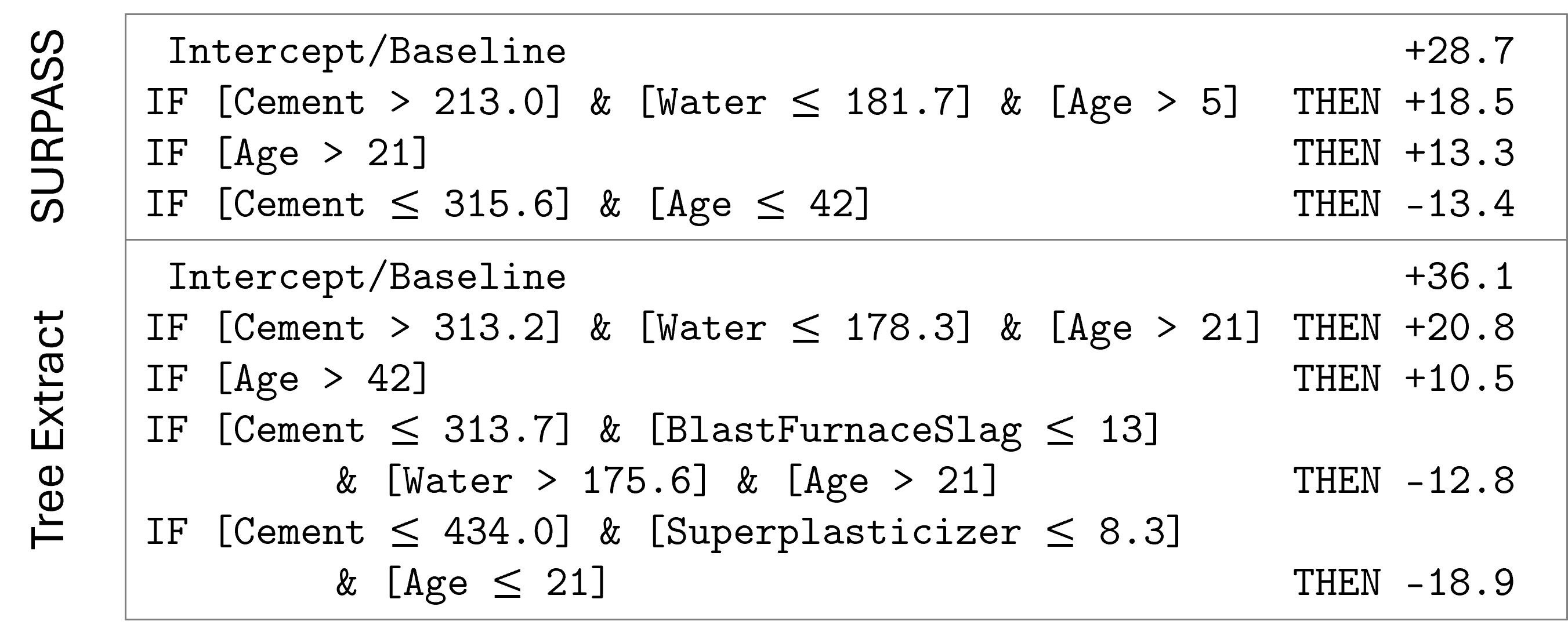}
    \end{minipage}\hfill
    \begin{minipage}[c]{0.39\linewidth}
        \caption{SoR models predicting concrete compressive strength \cite{OpenML2025}.}
        \label{fig:compact_compare}
    \end{minipage}
\end{figure}

As in Sections \ref{sec:benchmark}, \ref{sec:benchmark_multi}, our method often requires fewer rules/splits to reach the same accuracy as the baselines. Our models may be easier for users (1) to read to make a prediction; (2) to parse offline to obtain actionable insights; and (3) to learn, remember, and explain. This is demonstrated by models that predict concrete compressive strength (OpenML ID 44959 \cite{OpenML2025}) in \cref{fig:compact_compare}. The first (3-objective SURPASS) attains 68\% test $R^2$ using 3 rules, 6 splits. The second (Tree Extract, typically the highest-performing non-evolutionary method), attains 62\% test $R^2$ using 4 rules, 11 splits.

By interpreting rules under domain context, users can quantify how legal, physical, or operational principles affect predictions. In the absence of domain expertise, rules can be grounded by large language models (LLMs). Gemini 3.8 Flash Medium \cite{Gemini38Flash} contextualizes the first rule using materials science, partially excerpted here (prompt in \cref{sec:benchmark_hyperparameters}; interpretation demonstration does not intend to make scientific claims):
\textit{
``Governed by Abrams' Law, compressive strength scales inversely with the water-to-cement ratio; capping water at 181.7 kg/m$^3$ while maintaining cement above 213.0 kg/m$^3$ ensures a sufficiently low $w/c$ to reduce capillary porosity."
}

\section{Conclusion}

SURPASS uses a novel combination of evolutionary computation and explicit mathematical optimization to train sum-of-rules models. It builds models entirely from scratch via first-order methods and local search. A single execution of our algorithm simultaneously optimizes accuracy and any number of given complexity objectives to return a frontier of many sum-of-rules models. On 2 (3) objectives, SURPASS frontiers have strictly larger test hypervolume than all baselines on 38 (40) of 43 datasets. On datasets with $>$100k rows, SURPASS (2-obj) has the fastest average training time.

\begin{acks}
This publication was made possible by the generous support of the Government of Portugal through the Portuguese Foundation for International Cooperation in Science, Technology and Higher Education and was undertaken in the MIT Portugal Program. This material is based upon work supported by the National Science Foundation Graduate Research Fellowship Program under Grant No. 2141064. Any opinions, findings, and conclusions or recommendations expressed in this material are those of the authors and do not necessarily reflect the views of the National Science Foundation.
\end{acks}

\bibliographystyle{ACM-Reference-Format}
\bibliography{references}

\appendix

\begin{table*}[t]
\begin{minipage}[t]{0.80\textwidth}
    \centering
    \caption{44 benchmark datasets \cite{OpenML2025} (OpenML ID, \#rows, \#features (\#categorical)). The first 22 are regression; the last 22 are classification. Mean (1se) test metrics are aggregated per-dataset. ``Diff" is the per-trial hypervolume difference between SURPASS and the highest-mean-hypervolume baseline.}
    \label{tab:benchmark}
{\tiny
\setlength{\tabcolsep}{1pt}
\begin{tabular}{|l r r r|c c c l|c c l|c c c l|c c l|}
\hline
\multicolumn{4}{|c|}{Dataset} & \multicolumn{4}{c|}{Hypervolume (2-obj)} & \multicolumn{3}{c|}{Rank (2-obj)} & \multicolumn{4}{c|}{Hypervolume (3-obj)} & \multicolumn{3}{c|}{Rank (3-obj)} \\
\hline
\multirow{2}{*}{Name} & \multirow{2}{*}{ID} & \multirow{2}{*}{\begin{tabular}[c]{@{}c@{}}Rows\\(1,000s)\end{tabular}} & \multirow{2}{*}{\begin{tabular}[c]{@{}c@{}}Feats.\\(Cat.)\end{tabular}} & \multirow{2}{*}{\begin{tabular}[c]{@{}c@{}}SURPASS\\(2-obj)\end{tabular}} & \multicolumn{3}{c|}{Best Baseline} & \multirow{2}{*}{\begin{tabular}[c]{@{}c@{}}SURPASS\\(2-obj)\end{tabular}} & \multicolumn{2}{c|}{Best Baseline} & \multirow{2}{*}{\begin{tabular}[c]{@{}c@{}}SURPASS\\(3-obj)\end{tabular}} & \multicolumn{3}{c|}{Best Baseline} & \multirow{2}{*}{\begin{tabular}[c]{@{}c@{}}SURPASS\\(3-obj)\end{tabular}} & \multicolumn{2}{c|}{Best Baseline} \\
\cline{6-8}\cline{10-11}\cline{13-15}\cline{17-18}
& & & & & HV & Diff & Method & & Rank & Method & & HV & Diff & Method & & Rank & Method \\
\hline
space\_ga$^{\ddagger}$ & 507 & 3.1 & 6 & \textbf{.554 (.010)} & .508 (.011) & +.047 (.005) & DEAP (2) & \textbf{1.32 (.10)} & 2.99 (.26) & Tree Ext. & \textbf{.551 (.011)} & .507 (.011) & +.044 (.004) & SURP. (2) & \textbf{1.38 (.05)} & 3.48 (.20) & SURP. (2) \\
pollen$^{\ddagger}$ & 529 & 3.8 & 4 & \textbf{.571 (.005)} & .518 (.005) & +.053 (.005) & DEAP (2) & \textbf{1.09 (.02)} & 2.49 (.07) & DEAP (2) & \textbf{.564 (.004)} & .539 (.004) & +.025 (.003) & DEAP (3) & \textbf{1.30 (.03)} & 2.55 (.07) & DEAP (3) \\
wind$^{\dagger}$ & 503 & 6.6 & 14 & \textbf{.684 (.003)} & .656 (.003) & +.028 (.003) & DEAP (2) & \textbf{1.02 (.01)} & 2.79 (.19) & DEAP (2) & \textbf{.679 (.003)} & .664 (.002) & +.015 (.001) & DEAP (3) & \textbf{1.28 (.04)} & 2.58 (.06) & DEAP (3) \\
kin8nm$^{\ddagger}$ & 189 & 8.2 & 8 & \textbf{.487 (.002)} & .429 (.004) & +.058 (.003) & FCOGB & \textbf{1.12 (.03)} & 2.60 (.08) & FCOGB & \textbf{.465 (.002)} & .420 (.003) & +.044 (.003) & SURP. (2) & \textbf{1.36 (.05)} & 3.32 (.11) & SURP. (2) \\
cpu\_act$^{\dagger\S}$ & 197 & 8.2 & 21 & \textbf{.944 (.002)} & .925 (.002) & +.019 (.002) & Tree Ext. & \textbf{1.28 (.13)} & 2.91 (.22) & Tree Ext. & \textbf{.938 (.001)} & .932 (.002) & +.007 (.002) & DEAP (3) & \textbf{1.73 (.10)} & 3.03 (.20) & SURP. (2) \\
puma8NH$^{\ddagger}$ & 225 & 8.2 & 8 & \textbf{.615 (.004)} & .567 (.004) & +.048 (.004) & Tree Ext. & \textbf{1.01 (.01)} & 2.86 (.11) & Tree Ext. & \textbf{.600 (.005)} & .579 (.004) & +.020 (.002) & SURP. (2) & \textbf{1.25 (.04)} & 2.40 (.08) & SURP. (2) \\
bank8FM$^{\ddagger}$ & 572 & 8.2 & 8 & \textbf{.879 (.001)} & .825 (.003) & +.054 (.003) & DEAP (2) & \textbf{1.00 (.00)} & 2.34 (.06) & DEAP (2) & \textbf{.864 (.001)} & .851 (.002) & +.013 (.001) & SURP. (2) & \textbf{1.39 (.04)} & 2.11 (.05) & SURP. (2) \\
bank32nh & 558 & 8.2 & 32 & \textbf{.439 (.009)} & .397 (.007) & +.041 (.006) & DEAP (2) & \textbf{1.17 (.13)} & 2.87 (.19) & DEAP (2) & \textbf{.446 (.007)} & .409 (.007) & +.036 (.004) & DEAP (3) & \textbf{1.24 (.04)} & 2.88 (.13) & DEAP (3) \\
california$^{\ddagger\S}$ & 44025 & 21 & 8 & \textbf{.660 (.003)} & .590 (.003) & +.070 (.003) & Tree Ext. & \textbf{1.00 (.00)} & 2.63 (.06) & Tree Ext. & \textbf{.643 (.002)} & .592 (.003) & +.051 (.002) & DEAP (3) & \textbf{1.25 (.04)} & 3.02 (.07) & DEAP (3) \\
supercondu & 43174 & 21 & 81 & \textbf{.793 (.003)} & .743 (.003) & +.049 (.001) & Tree Ext. & \textbf{1.00 (.00)} & 2.57 (.11) & Tree Ext. & \textbf{.778 (.002)} & .728 (.002) & +.050 (.001) & SURP. (2) & \textbf{1.19 (.04)} & 2.53 (.06) & SURP. (2) \\
house\_16H$^{\dagger}$ & 574 & 23 & 16 & \textbf{.456 (.007)} & .409 (.006) & +.047 (.002) & Tree Ext. & \textbf{1.01 (.01)} & 2.55 (.09) & Tree Ext. & \textbf{.430 (.005)} & .387 (.006) & +.043 (.002) & SURP. (2) & \textbf{1.32 (.05)} & 2.92 (.08) & SURP. (2) \\
house\_8L$^{\ddagger}$ & 218 & 23 & 8 & \textbf{.560 (.006)} & .512 (.008) & +.048 (.005) & DEAP (2) & \textbf{1.01 (.01)} & 2.88 (.15) & DEAP (2) & \textbf{.553 (.005)} & .534 (.004) & +.020 (.002) & DEAP (3) & \textbf{1.27 (.04)} & 2.62 (.10) & DEAP (3) \\
sarcos$^{\dagger}$ & 43873 & 44 & 21 & \textbf{.749 (.001)} & .648 (.004) & +.101 (.004) & DEAP (2) & \textbf{1.00 (.00)} & 2.71 (.07) & DEAP (2) & \textbf{.722 (.001)} & .675 (.002) & +.048 (.002) & DEAP (3) & \textbf{1.39 (.03)} & 2.82 (.02) & DEAP (3) \\
physiochem$^{\ddagger}$ & 44963 & 46 & 9 & \textbf{.302 (.001)} & .265 (.001) & +.038 (.002) & Tree Ext. & \textbf{1.01 (.01)} & 2.34 (.06) & Tree Ext. & \textbf{.283 (.001)} & .255 (.001) & +.028 (.001) & SURP. (2) & \textbf{1.35 (.04)} & 2.86 (.05) & SURP. (2) \\
NASA\_PHM20$^{\dagger}$ & 42821 & 46 & 21 & \textbf{.570 (.002)} & .542 (.003) & +.028 (.003) & DEAP (2) & \textbf{1.00 (.00)} & 2.45 (.08) & DEAP (2) & \textbf{.560 (.002)} & .548 (.002) & +.013 (.001) & DEAP (3) & \textbf{1.39 (.03)} & 2.81 (.09) & DEAP (3) \\
CERN-Elect$^{\dagger}$ & 43429 & 100 & 17 & \textbf{.752 (.001)} & .636 (.003) & +.115 (.003) & Tree Ext. & \textbf{1.01 (.01)} & 2.92 (.11) & Tree Ext. & \textbf{.716 (.001)} & .685 (.001) & +.031 (.001) & DEAP (3) & \textbf{1.42 (.04)} & 2.40 (.08) & SURP. (2) \\
WorkersCom$^{\dagger}$ & 42876 & 100 & 13 (6) & .093 (.004) & .093 (.004) & +.000 (.001) & DEAP (2) & \textbf{2.07 (.26)} & 2.24 (.26) & DEAP (2) & .095 (.004) & .095 (.004) & -.000 (.001) & DEAP (3) & \textbf{2.01 (.26)} & 2.23 (.31) & DEAP (3) \\
black\_frid$^{\dagger\S}$ & 44057 & 167 & 9 (5) & \textbf{.553 (.001)} & .524 (.001) & +.029 (.001) & Tree Ext. & \textbf{1.01 (.01)} & 2.40 (.08) & Tree Ext. & \textbf{.543 (.001)} & .530 (.001) & +.012 (.001) & SURP. (2) & \textbf{1.54 (.05)} & 2.16 (.06) & SURP. (2) \\
SGEMM\_GPU\_$^{\dagger}$ & 43144 & 242 & 17 & \textbf{.952 (.000)} & .946 (.001) & +.006 (.001) & DEAP (2) & \textbf{1.49 (.03)} & 2.68 (.06) & DEAP (2) & .945 (.000) & \textbf{.946 (.000)} & -.001 (.000) & DEAP (3) & 2.87 (.08) & \textbf{1.67 (.15)} & DEAP (3) \\
Yolanda & 42705 & 400 & 100 & \textbf{.197 (.001)} & .176 (-) & +.019 (-) & Tree Ext. & \textbf{1.00 (.00)} & 2.00 (-) & Tree Ext. & \textbf{.181 (.001)} & .166 (.001) & +.015 (.000) & SURP. (2) & \textbf{1.35 (.03)} & 2.23 (.03) & SURP. (2) \\
BNG(cpu\_ac$^{\dagger}$ & 1190 & 1000 & 21 & \textbf{.410 (.001)} & .357 (.001) & +.054 (.001) & DEAP (2) & \textbf{1.00 (.00)} & 2.19 (.02) & DEAP (2) & \textbf{.402 (.001)} & .372 (.002) & +.032 (.001) & DEAP (3) & \textbf{1.20 (.03)} & 2.28 (.04) & SURP. (2) \\
ACSIncome$^{\ddagger}$ & 43141 & 1664 & 11 & \textbf{.313 (.001)} & .265 (.002) & +.048 (.002) & DEAP (2) & \textbf{1.00 (.00)} & 2.15 (.02) & DEAP (2) & \textbf{.299 (.001)} & .276 (.001) & +.023 (.001) & SURP. (2) & \textbf{1.34 (.03)} & 2.03 (.04) & SURP. (2) \\
\hline
credit-g$^{\S}$ & 31 & 1.0 & 20 (13) & \textbf{.480 (.015)} & .467 (.017) & +.013 (.018) & DEAP (2) & \textbf{3.65 (.63)} & 4.05 (.60) & GLRM (2) & \textbf{.503 (.017)} & .478 (.016) & +.026 (.007) & DEAP (3) & \textbf{2.22 (.29)} & 4.17 (.53) & DEAP (3) \\
pc4 & 1049 & 1.5 & 37 & .839 (.011) & .839 (.006) & -.001 (.011) & DEAP (2) & 2.72 (.45) & \textbf{2.67 (.41)} & DEAP (2) & \textbf{.858 (.008)} & .848 (.008) & +.010 (.005) & DEAP (3) & \textbf{1.84 (.17)} & 2.58 (.27) & DEAP (3) \\
pc3 & 1050 & 1.6 & 37 & .572 (.026) & \textbf{.581 (.029)} & -.009 (.012) & GLRM (2) & 3.05 (.57) & \textbf{2.24 (.25)} & GLRM (2) & \textbf{.608 (.023)} & .570 (.028) & +.038 (.009) & DEAP (3) & \textbf{1.87 (.20)} & 4.00 (.31) & GLRM (3) \\
kr-vs-kp & 3 & 3.2 & 36 (36) & \textbf{.960 (.001)} & .924 (.005) & +.035 (.005) & DEAP (2) & \textbf{1.16 (.05)} & 3.62 (.30) & FCOGB & \textbf{.941 (.001)} & .931 (.003) & +.009 (.003) & DEAP (3) & \textbf{1.89 (.07)} & 3.04 (.15) & DEAP (3) \\
ada\_prior & 1037 & 4.5 & 14 (8) & \textbf{.750 (.008)} & .720 (.008) & +.030 (.003) & Tree Ext. & \textbf{1.28 (.08)} & 3.31 (.19) & GLRM (2) & \textbf{.747 (.006)} & .721 (.007) & +.026 (.003) & DEAP (3) & \textbf{1.43 (.12)} & 3.40 (.24) & DEAP (3) \\
mushroom & 24 & 5.6 & 22 (22) & 1.000 (.000) & 1.000 (.000) & +.000 (.000) & GLRM (2) & 3.61 (.11) & 3.61 (.11) & GLRM (2) & \textbf{.999 (.000)} & .987 (.001) & +.012 (.001) & DEAP (3) & \textbf{4.59 (.10)} & 4.73 (.10) & GLRM (3) \\
jm1 & 1053 & 11 & 21 & \textbf{.433 (.007)} & .425 (.008) & +.008 (.002) & FCOGB & \textbf{1.64 (.12)} & 2.82 (.32) & FCOGB & \textbf{.434 (.006)} & .428 (.007) & +.006 (.003) & DEAP (3) & \textbf{1.80 (.20)} & 2.75 (.29) & DEAP (3) \\
PhishingWe & 4534 & 11 & 30 (30) & \textbf{.952 (.002)} & .942 (.002) & +.010 (.001) & DEAP (2) & \textbf{1.12 (.03)} & 3.31 (.23) & FCOGB & \textbf{.947 (.001)} & .944 (.002) & +.003 (.001) & DEAP (3) & \textbf{1.63 (.07)} & 2.79 (.11) & DEAP (3) \\
eeg-eye-st & 1471 & 15 & 14 & \textbf{.605 (.004)} & .511 (.006) & +.095 (.007) & FCOGB & \textbf{1.04 (.02)} & 3.02 (.23) & FCOGB & \textbf{.556 (.004)} & .511 (.004) & +.044 (.003) & SURP. (2) & \textbf{1.34 (.06)} & 2.87 (.07) & SURP. (2) \\
compass & 44162 & 17 & 17 (9) & \textbf{.514 (.005)} & .482 (.005) & +.032 (.002) & Boost. R. & \textbf{1.02 (.02)} & 3.79 (.33) & Boost. R. & \textbf{.510 (.005)} & .489 (.005) & +.021 (.002) & DEAP (3) & \textbf{1.27 (.04)} & 3.19 (.14) & DEAP (3) \\
MagicTeles$^{\S}$ & 1120 & 19 & 10 & \textbf{.766 (.003)} & .714 (.004) & +.051 (.004) & FCOGB & \textbf{1.06 (.02)} & 3.08 (.18) & FCOGB & \textbf{.745 (.003)} & .716 (.003) & +.029 (.002) & DEAP (3) & \textbf{1.46 (.04)} & 2.83 (.08) & SURP. (2) \\
default-of & 42477 & 30 & 23 & \textbf{.531 (.005)} & .505 (.005) & +.026 (.003) & DEAP (2) & \textbf{1.11 (.04)} & 3.49 (.27) & DEAP (2) & \textbf{.523 (.004)} & .511 (.004) & +.012 (.001) & DEAP (3) & \textbf{1.62 (.05)} & 2.84 (.10) & DEAP (3) \\
Click\_pred & 1220 & 40 & 9 & \textbf{.345 (.004)} & .325 (.005) & +.020 (.003) & DEAP (2) & \textbf{1.22 (.05)} & 3.00 (.28) & DEAP (2) & \textbf{.342 (.004)} & .328 (.005) & +.014 (.002) & DEAP (3) & \textbf{1.38 (.03)} & 2.89 (.10) & DEAP (3) \\
bank-marke & 1461 & 45 & 16 (9) & \textbf{.802 (.002)} & .751 (.003) & +.050 (.002) & GLRM (2) & \textbf{1.01 (.01)} & 2.26 (.07) & GLRM (2) & \textbf{.782 (.002)} & .739 (.002) & +.043 (.001) & SURP. (2) & \textbf{1.32 (.04)} & 2.68 (.05) & SURP. (2) \\
Diabetes13 & 45022 & 71 & 7 & \textbf{.277 (.003)} & .273 (.003) & +.004 (.001) & DEAP (2) & \textbf{1.26 (.11)} & 2.33 (.12) & DEAP (2) & \textbf{.274 (.002)} & .272 (.002) & +.002 (.000) & DEAP (3) & \textbf{1.74 (.18)} & 2.87 (.20) & DEAP (3) \\
numerai28. & 23517 & 96 & 21 & .048 (.001) & \textbf{.053 (.003)} & -.005 (.003) & Boost. R. & 3.29 (.41) & \textbf{2.06 (.23)} & Boost. R. & .053 (.003) & \textbf{.055 (.003)} & -.002 (.001) & DEAP (3) & 2.68 (.39) & \textbf{2.33 (.27)} & DEAP (3) \\
MiniBooNE$^{\S}$ & 41150 & 130 & 50 & \textbf{.898 (.001)} & .841 (.001) & +.056 (.001) & Tree Ext. & \textbf{1.00 (.00)} & 2.81 (.08) & Tree Ext. & \textbf{.883 (.000)} & .854 (.003) & +.028 (.003) & DEAP (3) & \textbf{1.42 (.03)} & 2.64 (.06) & SURP. (2) \\
skin-segme & 1502 & 245 & 3 & \textbf{.987 (.000)} & .976 (.001) & +.011 (.001) & FIRE & \textbf{1.01 (.01)} & 2.74 (.07) & Tree Ext. & \textbf{.977 (.000)} & .940 (.003) & +.037 (.003) & DEAP (2) & \textbf{1.34 (.06)} & 2.20 (.06) & SURP. (2) \\
Click\_pred & 1219 & 399 & 11 & \textbf{.353 (.002)} & .323 (.002) & +.030 (.002) & DEAP (2) & \textbf{1.00 (.00)} & 2.77 (.09) & DEAP (2) & \textbf{.346 (.002)} & .318 (.002) & +.028 (.001) & SURP. (2) & \textbf{1.12 (.02)} & 2.99 (.06) & SURP. (2) \\
sf-police- & 42344 & 539 & 6 (5) & \textbf{.162 (.001)} & .151 (.002) & +.012 (.001) & DEAP (2) & \textbf{1.13 (.08)} & 2.62 (.12) & DEAP (2) & \textbf{.164 (.001)} & .155 (.001) & +.008 (.001) & SURP. (2) & \textbf{1.10 (.02)} & 2.41 (.09) & SURP. (2) \\
airlines & 1169 & 539 & 7 (4) & .343 (.001) & \multicolumn{3}{c|}{All baselines out of memory} & -- & \multicolumn{2}{c|}{--} & \textbf{.343 (.001)} & .322 (.001) & +.021 (.001) & SURP. (2) & \textbf{1.10 (.05)} & 1.90 (.05) & SURP. (2) \\
BAF\_base & 46793 & 1000 & 31 (5) & \textbf{.680 (.002)} & .674 (.002) & +.007 (.002) & Boost. R. & \textbf{1.61 (.08)} & 1.84 (.07) & Boost. R. & \textbf{.679 (.002)} & .665 (.002) & +.014 (.001) & Boost. R. & \textbf{1.38 (.07)} & 2.51 (.06) & Boost. R. \\
\hline
\end{tabular}
$\dagger$ had all 1-3-rule models enumerated in (\cref{sec:pareto}); $\ddagger$ enumerated 1-4-rule models; $\S$ used for objective scaling (\cref{sec:scaling}).
}
\end{minipage}\hfill
\begin{minipage}[t]{0.185\textwidth}
    \centering
    \caption{Tuning path, starting (frozen) values underlined (bold).}
    \label{tab:tuning_path}
{\tiny
\setlength{\tabcolsep}{1.5pt}
\begin{tabular}{|l c c c|}
\hline
Value & HV & Rank & Runtime (s) \\
\hline
\multicolumn{4}{|l|}{{Subsample size $\eta$}} \\
2048 & .610 (.068) & 3.73 (.14) & \textbf{14.8 (2.2)} \\
4096 & .665 (.055) & 3.07 (.11) & 20.0 (2.4) \\
\textbf{8192} & .673 (.056) & 2.72 (.08) & 27.3 (3.9) \\
16384 & \textbf{.675 (.056)} & 2.51 (.11) & 41.7 (7.0) \\
$\infty$ & .655 (.066) & \textbf{2.51 (.13)} & 55.0 (21.0) \\
\hline
\multicolumn{4}{|l|}{{Bin count $Q$}} \\
64 & .672 (.056) & 3.17 (.12) & 26.8 (4.1) \\
128 & .673 (.056) & 3.01 (.05) & \textbf{26.4 (3.6)} \\
\underline{\textbf{256}} & \textbf{.673 (.056)} & \textbf{2.89 (.08)} & 27.0 (3.7) \\
512 & .673 (.056) & 2.92 (.05) & 27.4 (3.6) \\
1024 & .672 (.056) & 3.01 (.05) & 28.0 (3.6) \\
\hline
\multicolumn{4}{|l|}{{Objective dropout period $T'$}} \\
5 & .673 (.056) & 2.47 (.05) & 29.4 (4.3) \\
10 & \textbf{.674 (.056)} & \textbf{2.36 (.04)} & 28.1 (4.1) \\
\underline{\textbf{20}} & .673 (.056) & 2.40 (.03) & 27.4 (4.1) \\
$\infty$ & .670 (.057) & 2.76 (.07) & \textbf{25.8 (4.4)} \\
\hline
\multicolumn{4}{|l|}{{Generations $T$}} \\
50 & .671 (.057) & 3.78 (.15) & \textbf{15.6 (2.8)} \\
\underline{\textbf{100}} & .673 (.056) & 3.13 (.06) & 27.6 (4.0) \\
150 & .673 (.056) & 2.82 (.03) & 38.5 (4.6) \\
200 & .674 (.056) & 2.70 (.07) & 50.1 (5.5) \\
250 & \textbf{.674 (.056)} & \textbf{2.57 (.11)} & 62.1 (6.5) \\
\hline
\multicolumn{4}{|l|}{{Population size $P$}} \\
\textbf{50} & .672 (.057) & 3.06 (.06) & \textbf{18.5 (2.5)} \\
\underline{100} & .673 (.056) & 2.98 (.04) & 27.4 (3.9) \\
150 & .672 (.056) & 3.12 (.05) & 37.4 (5.6) \\
200 & \textbf{.674 (.056)} & \textbf{2.89 (.04)} & 48.3 (8.1) \\
250 & .674 (.056) & 2.95 (.05) & 59.4 (9.8) \\
\hline
\multicolumn{4}{|l|}{{Offspring elitism $E$}} \\
\underline{\textbf{1}} & .672 (.057) & 2.69 (.05) & \textbf{18.2 (2.3)} \\
2 & .674 (.056) & 2.47 (.04) & 27.0 (2.8) \\
3 & \textbf{.674 (.057)} & 2.43 (.04) & 36.1 (3.8) \\
$\infty$ & .674 (.056) & \textbf{2.40 (.04)} & 42.9 (4.4) \\
\hline
\multicolumn{4}{|l|}{{Ridge penalty $\alpha$}} \\
0.0001 & .676 (.057) & 2.10 (.12) & 17.6 (2.5) \\
\textbf{0.001} & \textbf{.679 (.056)} & \textbf{1.96 (.15)} & 18.0 (2.5) \\
\underline{0.01} & .672 (.057) & 2.46 (.09) & 18.5 (2.5) \\
0.1 & .630 (.054) & 3.75 (.11) & 17.3 (2.0) \\
1 & .504 (.057) & 4.74 (.14) & \textbf{14.3 (1.9)} \\
\hline
\multicolumn{4}{|l|}{{Population size (3-obj) $P$}} \\
200 & .668 (.056) & 3.21 (.07) & \textbf{61.9 (8.0)} \\
300 & .669 (.056) & 3.08 (.05) & 88.2 (12.9) \\
\textbf{400} & .669 (.056) & 2.89 (.03) & 117.3 (18.6) \\
500 & .669 (.056) & 2.94 (.05) & 138.9 (20.5) \\
600 & \textbf{.669 (.056)} & \textbf{2.88 (.06)} & 170.9 (24.6) \\
\hline
\multicolumn{4}{|l|}{{Generations (3-obj) $T$}} \\
\underline{100} & .669 (.056) & 3.56 (.10) & \textbf{112.6 (16.3)} \\
\textbf{150} & .670 (.056) & 3.19 (.04) & 161.8 (21.0) \\
200 & .671 (.056) & 2.98 (.03) & 211.8 (23.3) \\
250 & .671 (.056) & 2.73 (.05) & 272.4 (31.6) \\
300 & \textbf{.672 (.056)} & \textbf{2.54 (.07)} & 326.9 (35.9) \\
\hline
\end{tabular}
}
\end{minipage}
\end{table*}

\section{Rule Reoptimization Details}\label{sec:rule_reoptimize_appendix}

\subsection{Split Scoring}

Let $\theta_i := b + \sum_{j=1}^m \beta_j R_j(x_i)$ be the current SoR prediction \emph{before} the replacement (i.e., still using the original $\beta_a$). The prediction \emph{after} the replacement is $\phi_i = \theta_i + \tilde \beta R_z(x_i) - \beta_a R_a(x_i) + \tilde b - b$. Defining $u_i := \tilde \beta R_z(x_i) + \tilde b$ and $v_i := \beta_a R_a(x_i) + b$ gives $\phi_i - \theta_i = u_i - v_i$. A quadratic approximation \cite{Nesterov2018} of $\ell_i$ gives
\begin{align}
    \ell_i(\phi_i) &\approx \ell_i(\theta_i) + g_i(u_i - v_i) + \frac{1}{2} h_i (u_i - v_i)^2 \notag \\
    &= \frac{1}{2} h_i u_i^2 - w_i u_i + \left(\ell_i(\theta_i) - g_i v_i + \frac{1}{2} h_i v_i^2\right), \label{eq:split_taylor}
\end{align}
where $g_i := \ell_i'(\theta_i)$, $h_i := \ell_i''(\theta_i)$, and $w_i := h_i v_i - g_i$. Aggregating over $i$ using
\begin{equation} \label{eq:rule_split_stats}
\begin{aligned}
    H_z :&= \sum_{i=1}^n h_i \indicator{R_z(x_i) = 1}, & H :&= \sum_{i=1}^n h_i, \\
    W_z :&= \sum_{i=1}^n w_i \indicator{R_z(x_i) = 1}, & W :&= \sum_{i=1}^n w_i,
\end{aligned}
\end{equation}
dropping terms independent of $\tilde \beta, \tilde b$, and substituting the quadratic approximation \eqref{eq:split_taylor} for $\ell_i$, we approximate the smooth part of $\mathcal{P}_\lambda$  (omitting the $\indicator{\tilde \beta \neq 0} F_\lambda(R_z)$ term) by
\begin{align*}
    &\argmin_{\tilde \beta, \tilde b \in \bbr} \bigg\{ \frac{1}{2n} \sum_{i=1}^n h_i u_i^2 - \frac{1}{n} \sum_{i=1}^n w_i u_i + \alpha \tilde \beta^2 \bigg\} \\
    &= \argmin_{\tilde \beta, \tilde b \in \bbr} \bigg\{ \left(\frac{H_z}{2n} + \alpha\right) \tilde \beta^2 + \frac{H_z}{n} \tilde \beta \tilde b + \frac{H}{2n} \tilde b^2 - \frac{W_z}{n} \tilde \beta - \frac{W}{n} \tilde b \bigg\},
\end{align*}
where we leverage $R_z(x_i)^2 = R_z(x_i)$ to simplify terms. Solving the quadratic yields optimal $\tilde b^* = \frac{W - H_z \tilde \beta^*}{H}$ and $\tilde \beta^* = \frac{HW_z - H_z W}{H_z(H - H_z) + 2nH\alpha}$ with objective value, relative to the $\tilde \beta = 0$ solution, of
\begin{align}
    V_z := -\frac{(HW_z - H_z W)^2}{2nH(H_z(H - H_z) + 2nH\alpha)}. \label{eq:split_score}
\end{align}
The denominator vanishes only if $\alpha = 0$ and if $H_z = 0$ (no observation satisfies $R_z$) or $H_z = H$ (all observations satisfy $R_z$); in either case of $H_z$, the rule is uninformative, so we set $V_z = +\infty$. Adding the candidate rule is worthwhile when $V_z + F_\lambda(R_z) < 0$; otherwise the optimum lies at $\tilde \beta^* = 0$. Our task becomes choosing $\tilde s$ to minimize the score $Z_z := V_z + F_\lambda(R_z)$.

\subsection{Bin Statistics for Split Candidates}\label{sec:binstats}
We evaluate $Z_z$ over each feature $j$ by binning the training observations that satisfy $R$ and sweeping over splits defined by the bin boundaries, similar to XGBoost \cite{Chen2016}. For a continuous feature $j$, we partition the range of $x_{\cdot, j}$ into $Q$ bins by quantile cuts $\tau_{1, j} < \cdots < \tau_{Q-1, j}$, where $\tau_{q, j}$ is the $q/Q$ quantile. Bin $1$ contains observations with $x_{ij} \leq \tau_{1, j}$; bin $q \in \{2, \ldots, Q-1\}$ contains observations with $x_{ij} \in (\tau_{q-1, j}, \tau_{q, j}]$; bin $Q$ contains observations with $x_{ij} > \tau_{Q-1, j}$. Observations that do not satisfy $R$ are excluded from the bins. For a categorical feature $j$ with categories $C_1, \ldots, C_r$ that each contain at least one training observation satisfying the base rule $R$, we treat each of the $r$ categories as a bin.

A candidate split $\tilde s$ can only test observations that already satisfy the base rule $R$. Thus, we define necessary statistics over $R$ and over each bin. Let $H_R := \sum_{i=1}^n h_i \indicator{R(x_i) = 1}$ and $W_R := \sum_{i=1}^n w_i \indicator{R(x_i) = 1}$ be aggregates over observations satisfying $R$. Let $\tilde H_q := \sum_{i=1}^n h_i \indicator{x_{ij} \in \text{bin}_q}$ and $\tilde W_q := \sum_{i=1}^n w_i \indicator{x_{ij} \in \text{bin}_q}$ be aggregates over observations in each bin $q$.

\subsection{Finding the Best Split}\label{sec:splitfind}

Suppose for feature $j$ we have obtained bins as described by \cref{sec:binstats}. To obtain a split, we sort the bins left-to-right as described in the next paragraphs. For each bin $q$, we consider the \emph{forward split} that captures the observations in the bins to the right of bin $q$. We also consider the \emph{backward split} that captures the observations in the bins to the left of bin $q$ and the observations in bin $q$. The forward and backward splits are a partition with boundary at bin $q$.

For continuous feature $j$, we sort the bins in order of the quantiles used to define those bins. This forces the contiguous valid sets $(\tau_{q,j}, +\infty)$ for forward splits and $(-\infty, \tau_{q,j}]$ for backward splits.

For categorical feature $j$, we sort the bins in ascending order of $\tilde W_q / \tilde H_q$, which is the method of LightGBM \cite{Ke2017,lgbmdocs}. The sorting follows from the contiguous-sort result of Fisher \cite{Fisher1958}, though optimality does not hold when the category count exceeds the cap $B$. A resulting forward split's valid set is a set of categories, and the associated backward split's valid set is the complement.

Finally, for each forward split $\tilde s$ defined by the bin $q$, let $H'_q$ and $W'_q$ be the sums of the $\tilde H_p$ and the $\tilde W_p$ of the bins $p$ that are to the right of bin $q$, respectively. The $Z_z = V_z + F_\lambda(R_z)$ score of the new rule $R_z = R \cup \{\tilde s\}$ can be computed from $H_z = H'_q$ and $W_z = W'_q$; see \eqref{eq:split_score}. If $\tilde s$ is instead a backward split, then the score of the new rule is given by $H_z = H_R - H'_q$ and $W_z = W_R - W'_q$.

The computation of each $H_z, W_z$ can be amortized. Suppose bin $p$ is immediately to the right of $q$ in our sorting. Since $H'_q, W'_q$ are cumulative sums of the statistics of all the bins to the right of bin $q$, we can compute in constant time $H'_p = H'_q - \tilde H_p$ and $W'_p = W'_q - \tilde W_p$. In the categorical case, we omit valid sets of cardinality greater than $B$.
\Call{BestSplit}{} (\cref{alg:bestsplit}) is the split-finding procedure, and \Call{RuleReoptimize}{} (\cref{alg:reopt}) is the overall procedure.

\begin{algorithm}[h]
\caption{BestSplit (\cref{sec:splitfind})}
\label{alg:bestsplit}
\begin{algorithmic}[1]
\REQUIRE Base rule $R$, sample statistics $h, w$, objective weights $\lambda \in \bbr^\kappa_+$, incumbent split $s$
\STATE Compute $H, W, H_R, W_R$ as in \eqref{eq:rule_split_stats} and \cref{sec:binstats}
\STATE $V_R \gets$ value of $R$ in \eqref{eq:split_score} using $H_R, W_R$ in place of $H_z, W_z$
\FOR{$j = 1, \ldots, p$}
    \STATE Construct bins for feature $j$ as in \cref{sec:binstats}
    \STATE Sort the bins as in \cref{sec:splitfind}
    \STATE For each bin, compute the score of the forward and backward splits as in \cref{sec:splitfind}; let $Z^*$ be the lowest score encountered across the loop; let $\tilde s^*$ be the split that yielded $Z^*$
\ENDFOR
\STATE Let $Z_s$ be the score of $R \cup \{s\}$; let $Z_\emptyset \gets V_R + F_\lambda(R)$
\STATE If $Z_s \leq \min(Z_\emptyset, Z^*)$, \algorithmicreturn{} $s$ (keep incumbent); else if $Z_\emptyset \leq Z^*$, \algorithmicreturn{} $\emptyset$ (delete split); else \algorithmicreturn{} $\tilde s^*$ (accept new split)
\end{algorithmic}
\end{algorithm}

\begin{algorithm}[h]
\caption{RuleReoptimize (\cref{sec:reopt_overall})}
\label{alg:reopt}
\begin{algorithmic}[1]
\REQUIRE SoR model $(\beta, b)$, objective weights $\lambda \in \bbr^\kappa_+$
\STATE Choose random active rule $R_a$ where $\beta_a \neq 0$
\STATE Compute $h, w$ as in \eqref{eq:split_taylor}
\STATE $R \gets$ copy of $R_a$; $\beta_a \gets 0$
\FOR{each split $s \in R_a$ in random order}
    \STATE Remove $s$ from $R$;
    \STATE $\tilde s \gets \Call{BestSplit}{R, h, w, \lambda, s}$; if $\tilde s \neq \emptyset$, add $\tilde s$ to $R$
\ENDFOR
\STATE If $|R| < D$, $\tilde s \gets \Call{BestSplit}{R, h, w, \lambda, \emptyset}$; if $\tilde s \neq \emptyset$, add $\tilde s$ to $R$
\STATE Compute $V_R$ as in \eqref{eq:split_score}; if $V_R + F_\lambda(R) < 0$, then add $R$ to the active support by setting its coefficient to a nonzero placeholder
\RETURN $\Call{Backfit}{\beta}$
\end{algorithmic}
\end{algorithm}

\section{Experiment Details}\label{sec:benchmark_hyperparameters}

\begin{table}[t]
    \centering
    \caption{SURPASS test hypervolume win/ties/losses against baselines by dataset mean and by trial. ``Budgets" is the percent of rule counts (2-obj) or (rule, split) grid points (3-obj) where SURPASS has greater/within 0.001/less accuracy. For datasets exceeding 100k train rows, we list mean runtime and the number of trials without memory/time error.}
    \label{tab:baselines}
{\tiny
\setlength{\tabcolsep}{1.5pt}
\begin{tabular}{|l|ccc|ccc|cc|}
\hline
 & \multicolumn{3}{c|}{2 Objectives} & \multicolumn{3}{c|}{3 Objectives} & \multicolumn{2}{c|}{Datasets $>$100k rows} \\
Method & Datasets & Trials & Budgets (\%) & Datasets & Trials & Budgets (\%) & Runtime (s) & \# Non-error trials \\
\hline
SURPASS (2) & -- & -- & -- & 44/0/0 & 438/2/0 & 77/4/19 & 34 & 110 \\
SURPASS (3) & -- & -- & -- & -- & -- & -- & 283 & 110 \\
\hline
GLRM (2) & 36/1/1 & 356/10/14 & 91/3/7 & 38/0/0 & 380/0/0 & 95/3/2 & 828 & 50 \\
GLRM (3) & -- & -- & -- & 38/0/0 & 380/0/0 & 94/3/3 & 823 & 50 \\
DEAP (2) & 40/2/1 & 401/6/23 & 90/2/9 & 43/0/0 & 423/2/5 & 94/2/4 & 1157 & 100 \\
DEAP (3) & -- & -- & -- & 35/1/2 & 331/11/25 & 81/3/16 & 2701 & 38 \\
Tree Extract & 39/0/0 & 372/1/7 & 94/2/4 & 39/0/0 & 379/1/0 & 97/2/1 & 664 & 51 \\
FIRE & 39/0/0 & 387/0/3 & 98/1/1 & 39/0/0 & 390/0/0 & 99/1/0 & 423 & 60 \\
FIRE-F & 38/0/0 & 376/1/3 & 98/1/1 & 38/0/0 & 380/0/0 & 100/0/0 & 351 & 50 \\
FIGS & 43/0/0 & 425/1/4 & 95/1/4 & 43/0/0 & 429/1/0 & 98/1/1 & 397 & 100 \\
RuleFit & 41/0/0 & 396/6/1 & 97/2/1 & 41/0/0 & 403/0/0 & 98/2/0 & 46 & 73 \\
FCOGB & 23/0/0 & 222/0/4 & 93/3/4 & 23/0/0 & 225/0/1 & 95/3/2 & -- & 0 \\
Boosted Rules & 42/0/1 & 410/3/17 & 93/1/6 & 43/0/0 & 424/2/4 & 95/1/4 & 55 & 100 \\
\hline
\end{tabular}
}
\end{table}

As in \cref{sec:tuning}, baselines were tuned in the listed order on the 16 tuning datasets (\cref{sec:tuning}) with 5 trials each. The starting (frozen) value is underlined (bold). Tree Extract, FIRE, FIRE-F, and GLRM (2-obj) produce a frontier by tracing a grid of sparsity penalties from sparse to dense (each method uses its own penalty). We examined three grids: G1, 50 log-spaced values from $10^0$ to $10^{-5}$; G2, 100 values over the same range; and G3, 80 values from $10^1$ to $10^{-7}$. For GLRM (3-obj) we examined a 2-dimensional grid over its per-rule and rule-length penalties: H1, a $10 \times 10$ log-spaced grid from $10^0$ to $10^{-5}$ on each axis; H2, a $7 \times 7$ grid over the same range; H3, rays $\lambda_1 = c \lambda_0$ for $c \in \{0, 0.05, 0.2, 1, 5\}$ with 20 log-spaced values of $\lambda_0$ each; and H4, rays for $c \in \{0, 0.2, 1\}$ with 30 values each.

FIGS and FIRE-F return sums of trees. We compare sums of rules, so we cast each root-to-leaf path as a rule. A split shared by several leaves/rules is counted toward each of those rules.

\textbf{Tree Extract:} We fit a gradient-boosting tree ensemble \cite{Friedman2001} and extract one rule from each root-to-internal-node/-leaf path. We sweep the discrete per-rule penalty across a tuned grid via Tree Extract's \cite{Liu2026} warm-start procedure. Tuned: ridge penalty relative to mean squared error (.0692, \textbf{.00692}, .000692; example code \cite{Liu2026} uses .00692), number of trees (50, \underline{\textbf{100}}, 200), grid (\underline{\textbf{G1}}, G2, G3).

\textbf{FIRE:} Following example code of \cite{Liu2023}, we fit a random forest \cite{Breiman2001}, each tree considering $\sqrt{p}$ features. We extract rules from each root-to-leaf path. We use only the MCP penalty (omitting fusion). We sweep the MCP penalty across a tuned grid using their warm-start technique. Tuned: MCP shape $\gamma$ (\textbf{1.1}, 3, 10), number of trees (100, \textbf{250}, \underline{500}), MCP penalty grid (\underline{\textbf{G1}}, G2, G3).

\textbf{FIRE-F:} FIRE can fuse rules into trees to share splits \cite{Liu2023}. We keep FIRE's tuned values and tune the fusion penalty $\lambda_f$ in proportion to the MCP sparsity penalty $\lambda_s$. Tuned: $\lambda_f / \lambda_s$ (\textbf{0.5}, 1, 2).

\textbf{RuleFit:} Following the implementation of \cite{Molnar2025}, we extract a pool of rules from a gradient-boosting tree ensemble \cite{Friedman2001} of random tree sizes with max depth $D=5$. We obtain the frontier by using the rules as features in linear/logistic regression with a sequence of 50 Lasso penalties. In regression, we obtain Lasso penalties using sklearn's {\ttfamily lasso\_path}; in classification, we use a log-uniform grid from $10^{-4}$ to $10^4$ as in sklearn's default {\ttfamily LogisticRegressionCV} \cite{sklearn}. Tuned: mean tree size (2, 4, \textbf{8}), ensemble learning rate (0.001, \underline{0.01}, 0.1, 0.3, \textbf{1}), rule pool size (\textbf{250}, 1000, \underline{2000}).

\textbf{GLRM:} We use the implementation of \cite{aix360} with their feature binarizer. In the 2-objective case, we sweep their per-rule penalty across a tuned grid, holding all else at defaults and early-stopping when a model first exceeds 16 rules. In the 3-objective case, we sweep their per-rule and rule-length penalties along a tuned 2D grid. Tuned (2-obj): rule-length to rule penalty ratio (\textbf{0}, 0.2, 1), binarizer thresholds per feature (3, \underline{\textbf{9}}, 19), per-rule penalty grid (\underline{G1}, \textbf{G2}, G3). Then tuned (3-obj): penalty grid (H1, H2, H3, \textbf{H4}).

\textbf{FIGS \cite{Tan2025}:} To train a frontier, we sweep the rule budget from 1 to $K=16$, holding all else at defaults \cite{imodels2021}. FIGS did not require tuning because it directly optimizes under a rule budget.

\textbf{Boosted Rules:} Boosted Rules repeatedly adds 1-split rules. We fit a tuned number of boosting rounds and take its successive prefixes as the frontier, keeping models of at most $K = 16$ distinct rules (a round can re-select an existing rule). For regression, the implementation at \cite{imodels2021} returns the median rule prediction instead of a sum, so it is not exactly an SoR. Tuned: learning rate (0.1, 0.3, 0.5, \textbf{1}), max boosting rounds (16, 32, \underline{\textbf{64}}, 128).

\textbf{FCOGB:} FCOGB \cite{Yang2024} boosts rules of up to $D = 5$ splits, choosing each new rule under an orthogonal boosting objective. One run of 16 boosting rounds gives the frontier. Tuned: ridge penalty (0.1, \textbf{1}, 10, 100), thresholds per feature (5, \underline{\textbf{10}}, 20).

\textbf{DEAP NSGA-II:} For 2-objectives, DEAP NSGA-II runs 100 generations, 52 population to match SURPASS (52 is the nearest match by DEAP's binary tournament). It requires one-hot encoding. Each generation, crossover parents are selected using standard binary tournaments; for each parent pair, there is a tuned probability offspring are formed by swapping some parent rules. Offspring are then mutated with a tuned probability; if mutated, each split independently undergoes up to three mutations, each of which has tuned probability: set to a random feature, set to a random threshold from observed values, and flipping the valid set to its complement. It uses the SURPASS training loss. The 3-objective case matches SURPASS at 400 population, 150 generations. Tuned probabilities: crossover (.5, .7, \textbf{.9}), mutation (\underline{.1}, \textbf{.3}, 1), per-split feature/threshold/direction mutation (\textbf{(.15, .20, .10)}, \underline{(.3, .4, .2)}, (.6, .8, .4)).

Code, figures, tables, and LLM interpretation prompt assisted by Anthropic Claude Opus 4.8-5.5 \cite{Claude}. Interpretation prompt:\par{{\tiny ``You are a domain expert. Infer the domain from the target and features, then
interpret this sum-of-rules model: a prediction = intercept + the
coefficients of all satisfied rules (coefficients in target units, + raises
and - lowers; thresholds in feature units). For each rule, state whether it
is domain-sensible and, if so, explain why in \textasciitilde{}2 sentences -{}- citing
physical laws, mechanisms, or best practices (name a principle if one fits) and
tying the reasoning to the thresholds, how the conditions combine, and the
coefficient's sign and size. Do not modify, reorder, or invent rules; explain
only what is present; flag any rule that contradicts domain knowledge rather
than rationalizing it; no filler; present results concisely for a
deliverable report.
Target: concrete compressive strength (MPa), \textasciitilde{}2.3-82.6.
Features: cement, slag, fly\_ash, water, superplasticizer,
coarse\_aggregate, fine\_aggregate (kg/m\textasciicircum{}3); age (days).
Model: Intercept +28.7;
(1) IF [Cement \textgreater{} 213.0] \& [Water \textless= 181.7] \& [Age \textgreater{} 5] THEN +18.5;
(2) IF [Age \textgreater{} 21] THEN +13.3;
(3) IF [Cement \textless= 315.6] \& [Age \textless= 42] THEN -13.4.
"\par}}
\end{document}